%% file: main.tex
\documentclass{article}
\IfFileExists{microtype.sty}{\usepackage{microtype}}{}
\usepackage{graphicx}
\usepackage{booktabs}
\usepackage{tabularx}
\usepackage{amsmath}
\usepackage{amssymb}
\usepackage{pifont}
\newcommand{\cmark}{\ding{51}}
\newcommand{\xmark}{\ding{55}}
\IfFileExists{xurl.sty}{\usepackage{xurl}}{\usepackage{url}}
\usepackage{hyperref}
\newcommand{\theHalgorithm}{\arabic{algorithm}}
\usepackage[preprint]{icml2027}
\usepackage{colortbl}
\usepackage{multicol}
\IfFileExists{flushend.sty}{\usepackage{flushend}}{}

\renewcommand{\dbltopfraction}{0.92}
\renewcommand{\dblfloatpagefraction}{0.78}
\icmltitlerunning{ResGraft: Two-Regime Residual-Write Attribution and Selective Grafting}
\hypersetup{pdftitle={ResGraft: Two-Regime Residual-Write Attribution and Selective Grafting for Long-Video MLLMs}, pdfauthor={Qi Lu, Shiyan Tong, Shujie Li, Sen Li, Likun Shi, Xiaolong Jiang}}

\begin{document}
\twocolumn[
  \icmltitle{ResGraft: Two-Regime Residual-Write Attribution and Selective Grafting for Long-Video MLLMs}
  \makeatletter
  \stepcounter{@affiliationcounter}\newcounter{@affilustc}\setcounter{@affilustc}{\value{@affiliationcounter}}%
  \stepcounter{@affiliationcounter}\newcounter{@affilseu}\setcounter{@affilseu}{\value{@affiliationcounter}}%
  \stepcounter{@affiliationcounter}\newcounter{@affilxhs}\setcounter{@affilxhs}{\value{@affiliationcounter}}%
  \makeatother
  \begin{icmlauthorlist}
    \icmlauthor{Qi Lu}{ustc,xhs}
    \icmlauthor{Shiyan Tong}{seu,xhs}
    \icmlauthor{Shujie Li}{xhs}
    \icmlauthor{Sen Li}{xhs}
    \icmlauthor{Likun Shi}{xhs}
    \icmlauthor{Xiaolong Jiang}{xhs}
  \end{icmlauthorlist}
  \icmlaffiliation{ustc}{University of Science and Technology of China}
  \icmlaffiliation{seu}{Southeast University}
  \icmlaffiliation{xhs}{Xiaohongshu}
  \vskip 0.18in
]
\printAffiliationsAndNotice{}

\suppressfloats[t]
% BEGIN SECTION: motivation_figure
\begin{figure}[t]
  \centering
  \includegraphics[width=\columnwidth]{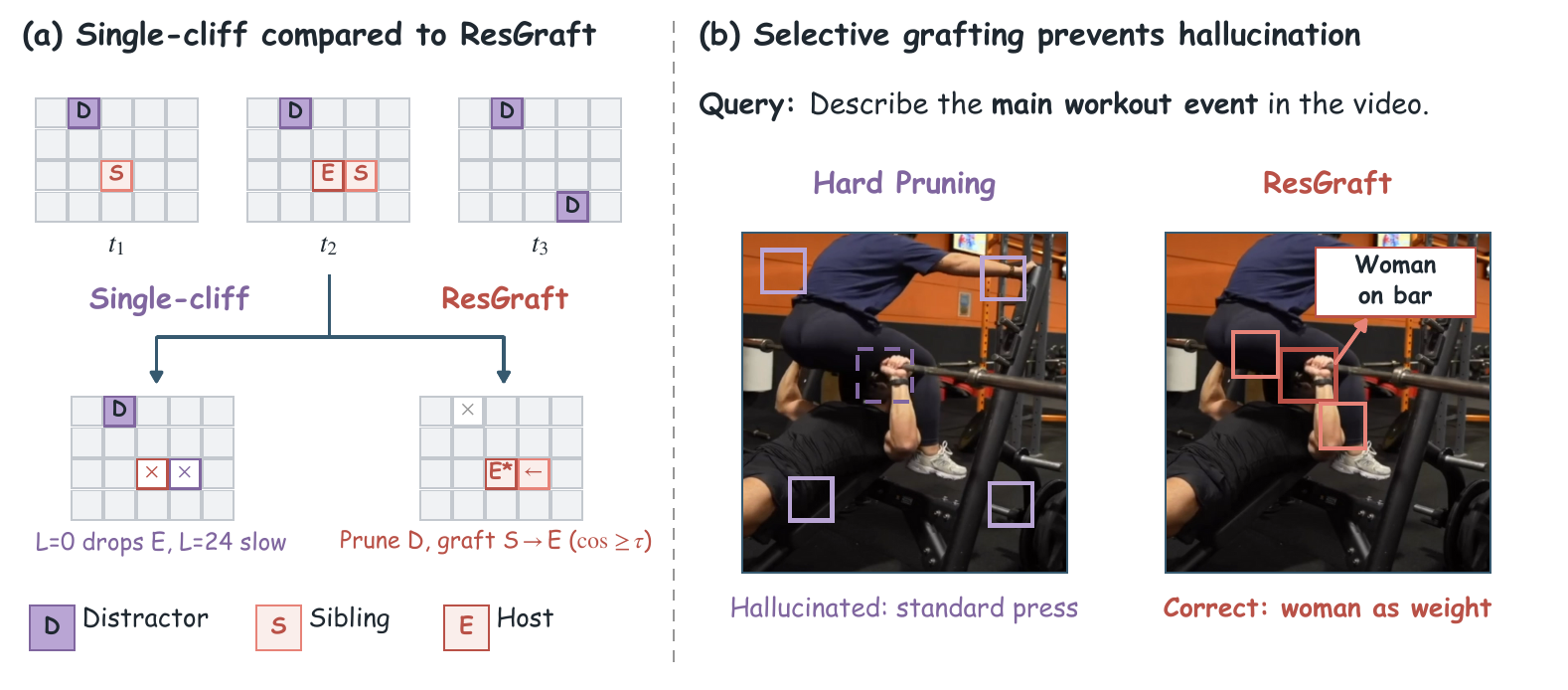}
  \caption{\textbf{Two-regime attribution and selective grafting.}
    In Panel~a, single-depth pruners drop evidence~$E$ early or cut late at high cost, whereas ResGraft removes distractors~$D$ across two regimes and grafts siblings~$S$ onto hosts~$E$.
    In Panel~b, grafting barbell-contact siblings prevents counter-prior gym hallucination.}
  \label{fig:motivation}
\end{figure}
% END SECTION: motivation_figure

% BEGIN SECTION: abstract
\begin{abstract}
Long-video multimodal large language models (MLLMs) incur severe prefill latency and memory overhead from dense visual token sequences.
Existing compressors face coupled trade-offs: entry pruning drops early visual cues, late pruning retains full sequences across most layers with millions of added parameters, hard pruning loses fine details resisting language priors, and ungated merging injects distractors.
We propose ResGraft, a unified two-regime framework aligning compression with early spatial consolidation and mid-decoder semantic convergence on a frozen backbone.
ResGraft scores tokens via precomputed output-projection Gram attribution calibrated via compact counterfactual Direct Preference Optimization (DPO), guarded by a variance inflation factor (VIF) gate, and applies compatibility-gated sibling grafting within one millisecond per stage.
With one frozen checkpoint per backbone, ResGraft leads all compressed baselines across LongVideoBench, Video-MME, and MLVU with up to 42.2\% fewer token-layers than GlimpsePrune, transfers zero-shot to InternVL2.5-8B at 67.2\% lower compute, reaches 34.77\% description accuracy on EventHallusion, and boosts two-replica serving throughput by up to 20.6\%.
Our code is available at \href{https://anonymous.4open.science/r/ResGraft-D6B5}{\textcolor{blue}{https://anonymous.4open.science/r/ResGraft-D6B5}}.
\end{abstract}
% END SECTION: abstract

% BEGIN SECTION: introduction
\section{Introduction}
\label{sec:introduction}

Long-video MLLMs such as Qwen3-VL~\citep{DBLP:journals/corr/abs-2511-21631}, LLaVA-Video~\citep{DBLP:journals/tmlr/ZhangWLLMLL25}, and InternVL2.5~\citep{chen2024expanding} feed thousands of visual tokens per clip into the language decoder, making prefill compute and memory bandwidth the primary serving bottlenecks.
While video streams carry heavy spatiotemporal redundancy, pruning them safely is delicate: stripping away background clutter must not erase the brief motions and fine local cues that support targeted reasoning and keep open-ended descriptions faithful to the scene.

Existing approaches remain constrained by two coupled trade-offs illustrated in Figure~\ref{fig:motivation}a.
The first concerns when to compress.
Pruning at decoder entry~\citep{DBLP:conf/eccv/KimKMWMMP26,DBLP:conf/iclr/FanCXLJT26,DBLP:conf/iclr/TangEKMWC26,DBLP:journals/corr/abs-2605-10050,zhu2026visionselector} risks discarding visual evidence~$E$ before cross-frame interactions establish its relevance to the query, whereas deferring pruning to deeper layers~\citep{zeng2026glimpseprune} provides richer semantic context at the cost of propagating distractors~$D$ through preceding layers.
The second concerns what to preserve.
Even when evidence~$E$ is retained, visually similar sibling tokens~$S$ may carry complementary fine-grained cues essential for distinguishing closely related events.
Hard pruning indiscriminately discards these cues alongside distractors, whereas ungated merging~\citep{bolya2023tome} risks diluting the retained evidence with irrelevant features from~$D$.
These considerations motivate our central question: \emph{How can visual token compression exploit the evolving representations of a frozen decoder to eliminate redundancy early while preserving the fine-grained evidence required for faithful reasoning and generation?}

To answer this question, we investigate how visual evidence evolves across decoder layers and how it is distributed among visual tokens.
Our analysis reveals two insights.
First, spatial redundancy and semantic relevance emerge at different stages of decoding.
Early layers exhibit substantial local spatial redundancy while token importance remains weakly aligned with the final prediction.
As cross-frame information accumulates, intermediate predictions converge toward the final output, and token importance becomes more closely aligned with the model's decision.
This separation suggests that spatial redundancy can be reduced early, while semantic selection can be deferred until sufficient contextual information becomes available.
Second, tokens deemed redundant differ in their relationship to retained evidence.
Low-similarity distractors contribute little relevant information, whereas highly similar sibling tokens often encode complementary local details.
Figure~\ref{fig:motivation}b illustrates this distinction through a counter-prior event in which subtle contact cues along the barbell distinguish the observed interaction from a conventional bench press.
Preserving such cues requires selectively consolidating complementary evidence while excluding unrelated distractors.

Building on these insights, we propose ResGraft, a unified framework for visual token compression that combines two-regime residual-write attribution with compatibility-gated sibling grafting on a frozen decoder.
To determine \emph{when to compress}, ResGraft progressively reduces visual tokens at two distinct stages, exploiting local spatial redundancy in early layers and semantic convergence in intermediate layers.
At each stage, ResGraft quantifies each token's contribution to the residual stream through precomputed output-projection Gram matrices.
A compact attribution module calibrated via counterfactual Direct Preference Optimization (DPO) integrates complementary attention readouts, with a variance inflation factor (VIF) gate controlling answer-slot contributions under collinear prompts.
To determine \emph{what to preserve}, ResGraft evaluates the compatibility of each discarded token with its nearest retained host, selectively grafting complementary siblings into the residual stream while removing unrelated distractors.
Together, these mechanisms reduce visual computation throughout the decoder while preserving fine-grained evidence for both targeted reasoning and faithful open-ended generation.

We evaluate ResGraft across five benchmarks and three model families using a single frozen checkpoint per backbone.
On both Qwen3-VL-8B and LLaVA-Video-7B, ResGraft achieves the highest mean accuracy among the evaluated compression methods on long-video question answering while processing up to 42.2\% fewer visual token-layers than GlimpsePrune.
On Qwen3-VL-8B, these computational savings translate into higher serving throughput, while selective grafting improves open-ended event description accuracy beyond that of the unpruned model.
ResGraft also transfers to InternVL2.5-8B without additional calibration, retaining 98.42\% of the original model's accuracy.
By aligning compression with the progression of visual reasoning and selectively consolidating complementary evidence, ResGraft reduces the computational cost of long-video understanding while preserving the fine-grained visual cues needed for faithful reasoning and generation.

Our contributions are summarized as follows:
\begin{itemize}
  \item We identify two distinct regimes for visual token compression, characterized by early spatial redundancy and mid-decoder semantic convergence.

  \item We introduce ResGraft, which combines two-regime residual-write attribution with selective grafting to preserve fine-grained visual evidence during compression.

  \item ResGraft achieves leading long-video QA accuracy with up to 42.2\% fewer visual token-layers than GlimpsePrune and surpasses the unpruned model on EventHallusion descriptions.
\end{itemize}
% END SECTION: introduction

% BEGIN SECTION: related_work
\section{Related Work}
\label{sec:related-work}

\begin{figure*}[t]
  \centering
  \includegraphics[width=\textwidth]{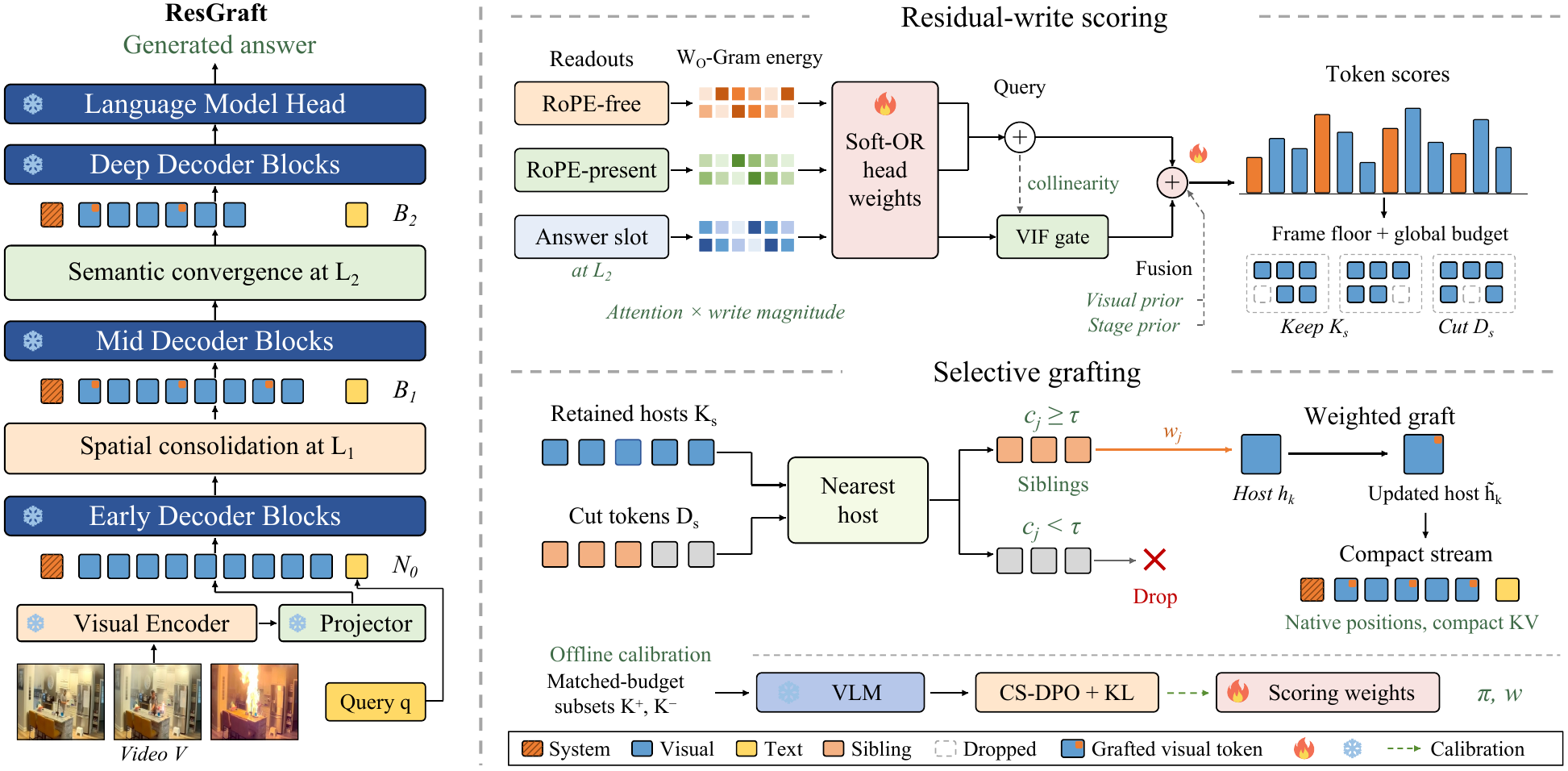}
  \caption{\textbf{Overview of the ResGraft framework.}
    Left: two-regime inference compresses visual tokens across frozen early, mid, and deep decoder blocks via spatial consolidation at $L_1$ and semantic convergence at $L_2$.
    Top right: residual-write scoring evaluates output-projection Gram energies across RoPE-free, RoPE-present, and Stage-2 answer-slot readouts, combining Soft-OR head weights $\boldsymbol{\pi}$, scalar weights $\mathbf{w}$, visual and stage priors, and the collinearity gate under a per-frame floor and global budget to partition tokens into hosts $\mathcal{K}_s$ and cut tokens $\mathcal{D}_s$.
    Middle right: selective grafting matches each cut token to its nearest host, grafting compatible siblings onto $\mathbf{h}_k$ with weight $w_j$ to produce $\tilde{\mathbf{h}}_k$ while dropping incompatible distractors and preserving native positions and a compact KV cache.
    Bottom right: offline calibration fits strictly $\boldsymbol{\pi}$ and $\mathbf{w}$ via matched-budget counterfactual subsets on the frozen model.}
  \label{fig:method}
\end{figure*}

\noindent\textbf{Visual token pruning and merging.}
Early decoder pruners such as FastV~\citep{DBLP:conf/eccv/ChenZLBLZC24} rank visual tokens using shallow scalar attention, whereas VisionZip~\citep{Yang_2025_CVPR}, LLaVA-PruMerge~\citep{Shang_2025_ICCV}, and DivPrune~\citep{Alvar_2025_CVPR} select dominant or diverse tokens before decoding.
For video MLLMs, LongVU~\citep{DBLP:conf/icml/ShenX0W0ZLXVBL025}, FlashVID~\citep{DBLP:conf/iclr/FanCXLJT26}, SURGE~\citep{DBLP:conf/iclr/TangEKMWC26}, and EchoPrune~\citep{DBLP:journals/corr/abs-2605-10050} reduce inter-frame redundancy at decoder entry.
Learnable selectors include VisionSelector~\citep{zhu2026visionselector}, which learns pre-decoder selection, and GlimpsePrune~\citep{zeng2026glimpseprune}, which defers pruning to deep decoder layers using over 22M parameters.
In parallel, merging methods such as Token Merging~\citep{bolya2023tome} and tree-based FlashVID~\citep{DBLP:conf/iclr/FanCXLJT26} fold dropped tokens into retained features without verifying semantic compatibility.
Whereas pure pruning balances compute savings against detail loss and ungated merging folds background clutter into retained tokens, ResGraft unifies both directions through two-regime residual-write attribution and compatibility-gated sibling grafting.

\noindent\textbf{Attention sinks, residual streams, and positional routing.}
StreamingLLM~\citep{DBLP:conf/iclr/XiaoTCHL24} and \citet{sun2024massive} show that scalar attention concentrates on input-independent sinks in language models, while \citet{DBLP:conf/iclr/DarcetOMB24}, \citet{ICLR2025_da8a39bc}, and \citet{luo2025sinksinkvisualinformation} examine visual register pathways in multimodal decoders.
SToP~\citep{DBLP:conf/eccv/KimKMWMMP26} adjusts pruning using question-agnostic persistence heuristics.
Because scalar attention ignores value norms and decays with rotary distance~\citep{su2024roformer}, ResGraft measures exact output-projected residual-write energy across RoPE-free, RoPE-present, and VIF-gated answer-slot readouts, quantifying each visual token's residual update.
We further connect multi-regime compaction to FlashAttention-2~\citep{dao2024flashattention2} dynamic-shape serving behavior.
% END SECTION: related_work

% BEGIN SECTION: method
\section{Method}
\label{sec:method}

As illustrated in Figure~\ref{fig:method}, ResGraft aligns visual token compression with frozen decoder geometry through two-regime residual-write attribution, zero-hyperparameter collinearity gating, compact counterfactual calibration, and compatibility-gated sibling grafting.

\subsection{Problem Formulation}
\label{sec:problem}

Consider an $L$-layer autoregressive video MLLM receiving a visual token index set $\mathcal{I}$ of size $N_0$ across $T$ temporal groups together with a text prompt set $\mathcal{Q}$.
For ground-truth answer $y$, compressed visual subset $V_{\mathcal{K}}$ indexed by retained set $\mathcal{K}$, query $q$, and decoder logits $\ell_a$, ideal compression reduces average visual token-layer load $\bar{N}$ while maximizing the correct-answer decision margin
\begin{equation}
  m(\mathcal{K}, q) = \ell_y(V_{\mathcal{K}}, q) - \max_{a \neq y}\ell_a(V_{\mathcal{K}}, q).
  \label{eq:margin}
\end{equation}
Any single-depth pruner faces a direct trade-off between compression timing and decision fidelity: entry-level pruning minimizes $\bar{N}$ before cross-modal attention identifies query-relevant patches, whereas late single-depth pruning preserves $m(\mathcal{K}, q)$ only by propagating all $N_0$ tokens across most decoder blocks.
Our target is to minimize the average visual token-layer load $\bar{N}$ while preserving the decision margin $m(\mathcal{K}, q)$ for question answering and the fine-grained visual evidence required for faithful open-ended generation.

\subsection{Two-Regime Residual-Write Attribution}
\label{sec:pyramid}

\paragraph{Two-regime compression schedule.}
Guided by the decoder phase structure in Figure~\ref{fig:method} and Appendix~\ref{app:mechanisms}, ResGraft compresses visual tokens across two progressive regimes.
Early spatial consolidation at layer $L_1$ reduces the $N_0$ input tokens to intermediate budget $B_1$, eliminating local patch redundancy before cross-frame routing, whereas mid-decoder semantic convergence at layer $L_2$ compacts $B_1$ to final budget $B_2$ once contextual alignment stabilizes.
This schedule lowers the average visual token-layer load to
\begin{equation}
  \bar{N}_{\mathrm{reg}} = \frac{L_1 N_0 + (L_2 - L_1) B_1 + (L - L_2) B_2}{L},
  \label{eq:pyr-budget}
\end{equation}
substantially reducing decoder computation relative to late single-depth pruning without truncating query-relevant evidence at decoder entry.

\paragraph{Output-projection Gram attribution.}
Raw scalar attention $\alpha_{h,q,i}^{(\ell)}$ misrepresents causal visual importance because attention sinks attract high weight while writing negligible updates through their value projections~\citep{sun2024massive,ICLR2025_da8a39bc}.
At boundary layer $\ell$, we quantify each visual token $i$'s direct residual-stream contribution through head $h$, output projection slice $W_{O,h}^{(\ell)}$, and value vector $\mathbf{v}_{h,i}^{(\ell)}$ via its maximum output-projected write magnitude over prompt tokens $\mathcal{Q}$,
\begin{equation}
  e_{h,i}^{(\ell)} = \max_{q \in \mathcal{Q}}\, \alpha_{h,q,i}^{(\ell)} \bigl\|W_{O,h}^{(\ell)} \mathbf{v}_{h,i}^{(\ell)}\bigr\|_2.
  \label{eq:wo-energy}
\end{equation}
Precomputing per-head Gram matrices $G_h^{(\ell)}$ at initialization evaluates this norm exactly without online full-dimension projections.
To counteract rotary distance attenuation across long videos~\citep{su2024roformer}, we evaluate \eqref{eq:wo-energy} under both RoPE-present and RoPE-free attention at each boundary, and additionally extract the final answer-slot readout at $L_2$.
Each readout channel $c$ is aggregated across all $H$ heads through a learned Soft-OR simplex $\boldsymbol{\pi}_c^{(\ell)}$ and standardized over visual tokens as
\begin{equation}
  s_c^{(\ell)}(i) = \mathrm{zscore}_i\!\left[\log\!\left(\sum_{h=1}^{H} \pi_{c,h}^{(\ell)}\, e_{c,h,i}^{(\ell)} + \varepsilon\right)\right],
  \label{eq:soft-or}
\end{equation}
acting as a smooth, scale-invariant maximum that elevates any token written strongly by a specialized head.

\paragraph{Collinearity-gated fusion and partitioning.}
Fusing the standardized RoPE-free and RoPE-present scores with scalar weights forms the dual-readout query score $s_q$.
While the answer-slot readout $s_{\mathrm{last}}$ sharpens localization on targeted questions, it collapses onto $s_q$ with high Pearson correlation $\rho_c$ under generic open-ended prompts, amplifying static language priors.
Measuring this redundancy via the regression VIF under the standard severe-multicollinearity cutoff $\kappa_{\mathrm{VIF}}$ yields the zero-hyperparameter gate
\begin{equation}
  g_{\mathrm{VIF}} = \mathbf{1}\!\left[\mathrm{VIF} < \kappa_{\mathrm{VIF}}\right] = \mathbf{1}\!\left[1 - \rho_c^2 > \kappa_{\mathrm{VIF}}^{-1}\right].
  \label{eq:vif-gate}
\end{equation}
Combining this gated answer-slot channel with $s_q$, the input visual-norm prior $z_0$, and the Stage-1 score prior $z_1$ produces the Stage-2 attribution score
\begin{equation}
  s^{(L_2)} = w_0 z_0 + w_1 z_1 + s_q + w_{\mathrm{last}} g_{\mathrm{VIF}} s_{\mathrm{last}},
  \label{eq:s2-score}
\end{equation}
whereas Stage~1 applies the matching dual-readout query score and visual prior.
Across both regimes, trainable weights $\boldsymbol{\pi}$ and $\mathbf{w}$ scale linearly with head count $H$ without auxiliary MLPs.
At each boundary $s$, top-scoring tokens are partitioned under a per-frame floor $\rho$ and global budget $B_s$ into retained hosts $\mathcal{K}_s$ and discarded tokens $\mathcal{D}_s$ while preserving compacted key-value (KV) caches.

\subsection{Selective Sibling Grafting}
\label{sec:ssra}

Hard pruning sharpens downstream attention by removing background clutter yet discards subtle visual cues distributed across adjacent redundant patches, whereas ungated merging~\citep{bolya2023tome} retains local density by folding unrelated distractors into retained tokens.
ResGraft resolves this trade-off through Selective Sibling Grafting, testing every discarded token for geometric compatibility against retained hosts before updating the residual stream.
Given retained host set $\mathcal{K}_s$, discarded cut set $\mathcal{D}_s$, and post-layer hidden states $\mathbf{h}_i$, each cut token $j$ locates its nearest host in cosine space as
\begin{equation}
  k^*(j) = \arg\max_{k \in \mathcal{K}_s} \cos(\mathbf{h}_j, \mathbf{h}_k),
  \label{eq:nn}
\end{equation}
with compatibility $c_j$ denoting the cosine similarity between cut token $j$ and host $k^*(j)$.
Compatibility threshold $\tau$ hard-prunes incompatible distractors below $\tau$ while scaling compatible siblings by gain $\gamma$ and attribution-difference sigmoid $\sigma$ to form the grafting weight
\begin{equation}
  w_j = \gamma \max\!\left(0, \frac{c_j - \tau}{1 - \tau}\right) \sigma\!\left(s_j - s_{k^*(j)}\right).
  \label{eq:graft-weight}
\end{equation}
Each retained host state $\mathbf{h}_k$ is then updated into $\tilde{\mathbf{h}}_k$ by weighted grafting over its assigned siblings:
\begin{equation}
  \tilde{\mathbf{h}}_k = \frac{\mathbf{h}_k + \sum_{j \in \mathcal{D}_s:\, k^*(j)=k} w_j \mathbf{h}_j}{1 + \sum_{j \in \mathcal{D}_s:\, k^*(j)=k} w_j}.
  \label{eq:ssra}
\end{equation}
Because only siblings exceeding $\tau$ enter \eqref{eq:ssra}, directional drift of every updated host remains tightly bounded by $\tau$ while incompatible distractors are strictly excluded.
Implemented via a single BF16 cosine product and fused indexed addition, Selective Sibling Grafting adds zero trainable parameters and executes in under one millisecond per stage.

\subsection{Joint Counterfactual DPO Calibration}
\label{sec:training}

% BEGIN TABLE: main_results
\begin{table*}[t]
  \centering
  \caption{\textbf{Accuracy comparison on Qwen3-VL-8B and LLaVA-Video-7B across three long-video benchmarks.}
    All evaluations use 32 frames spanning 6,208 questions per backbone, comprising 1,337 LongVideoBench, 2,700 Video-MME, and 2,171 MLVU questions.
    Params denotes learned pruner parameters and Avg.\ Tok reports average visual content tokens per decoder layer.
    One single frozen ResGraft checkpoint per backbone is evaluated consistently across all tables and figures.
    Bold and underlined values mark the best and second-best compressed scores per backbone, with gray rows highlighting ResGraft and blue superscripts reporting percentage-point gains over GlimpsePrune.
    Symbols $^{\dagger}$, $^{\ddagger}$, and $^{\S}$ denote spatiotemporal SToP, visual FlashVID, and controlled retrained adaptations, respectively.}
  \label{tab:main-results}
  \begingroup
  \fontsize{7.8}{9.4}\selectfont
  \definecolor{ssrarow}{gray}{0.92}
  \definecolor{ssradelta}{RGB}{60,70,210}
  \setlength{\tabcolsep}{3.6pt}
  \renewcommand{\arraystretch}{1.14}
  \begin{tabularx}{\textwidth}{@{}lrr*{6}{>{\centering\arraybackslash}X}cc@{}}
    \toprule
    \textbf{Method} & \textbf{Params} & \textbf{Avg.\ Tok$\downarrow$}
      & \multicolumn{2}{c}{\textbf{LongVideoBench}}
      & \multicolumn{2}{c}{\textbf{Video-MME}}
      & \multicolumn{2}{c}{\textbf{MLVU}}
      & \textbf{Avg.$\uparrow$} & \textbf{Ret.} \\
    \cmidrule(lr){4-5}\cmidrule(lr){6-7}\cmidrule(lr){8-9}
    & & & Overall & Longest & Overall & Long & Overall & Macro & \% & \% \\
    \midrule
    \multicolumn{11}{@{}l@{}}{\textbf{Qwen3-VL-8B}, 36 layers, M-RoPE and DeepStack, 352$\times$352} \\
    Full, unpruned & 0 & 1,936.0 & 58.49 & 48.58 & 63.30 & 55.11 & 64.07 & 62.79 & 61.95 & 100.00 \\
    SToP$^{\dagger}$, $L{=}0$ & 0 & 1,024.0 & 57.22 & 47.70 & 61.19 & 53.22 & 62.23 & 61.07 & 60.21 & 97.19 \\
    FlashVID$^{\ddagger}$, $L{=}0$ & 0 & 1,024.0 & 57.67 & 47.16 & 61.48 & 53.22 & 63.10 & 61.75 & 60.75 & 98.06 \\
    SURGE, $L{=}0$ & 0 & 1,024.0 & 56.99 & 47.70 & 61.22 & 53.22 & 63.15 & 61.87 & 60.46 & 97.58 \\
    EchoPrune, $L{=}0$ & 0 & 1,024.0 & 57.52 & 47.16 & 61.52 & 53.67 & 62.55 & 61.48 & 60.53 & 97.70 \\
    VisionSelector$^{\S}$, $L{=}0$ & 16.8M & 1,024.0 & 54.30 & 44.86 & 61.41 & 53.56 & 62.14 & 61.41 & 59.28 & 95.69 \\
    GlimpsePrune$^{\S}$, $L{=}24$ & 26.1M & 1,632.0 & \textbf{58.56} & \textbf{49.11} & \underline{63.15} & \textbf{54.89} & \underline{63.93} & \underline{62.66} & \underline{61.88} & \underline{99.89} \\
    \rowcolor{ssrarow}
    \textbf{ResGraft (ours)} & \textbf{169} & 1,284.9 & \underline{58.49} & \textbf{49.11} & \textbf{63.19} & \underline{54.56} & \textbf{64.12} & \textbf{62.79} & \textbf{61.93}\textsuperscript{\textcolor{ssradelta}{$+0.05$}} & \textbf{99.97} \\
    \midrule
    \multicolumn{11}{@{}l@{}}{\textbf{LLaVA-Video-7B}, 28 layers, SigLIP and Qwen2, 352$\times$352} \\
    Full, unpruned & 0 & 6,272.0 & 55.27 & 46.10 & 60.70 & 50.11 & 65.55 & 62.61 & 60.51 & 100.00 \\
    SToP$^{\dagger}$, $L{=}0$ & 0 & 1,024.0 & 53.70 & 44.33 & 55.96 & 48.00 & 63.61 & 60.37 & 57.76 & 95.46 \\
    FlashVID$^{\ddagger}$, $L{=}0$ & 0 & 1,024.0 & 51.91 & 43.97 & 57.22 & 47.78 & 63.33 & 60.35 & 57.49 & 95.01 \\
    SURGE, $L{=}0$ & 0 & 1,024.0 & 53.10 & 43.79 & 56.81 & 47.11 & 62.60 & 59.66 & 57.51 & 95.04 \\
    EchoPrune, $L{=}0$ & 0 & 1,024.0 & 51.61 & 42.73 & 56.07 & 47.00 & 61.03 & 58.67 & 56.24 & 92.94 \\
    VisionSelector$^{\S}$, $L{=}0$ & 12.8M & 1,024.0 & 51.46 & 43.62 & 54.56 & 47.11 & 60.62 & 58.43 & 55.54 & 91.79 \\
    GlimpsePrune$^{\S}$, $L{=}19$ & 22.1M & 4,585.1 & \underline{55.80} & \underline{46.45} & \textbf{61.07} & \textbf{50.67} & \textbf{65.50} & \textbf{62.56} & \underline{60.79} & \underline{100.46} \\
    \rowcolor{ssrarow}
    \textbf{ResGraft (ours)} & \textbf{149} & 2,651.4 & \textbf{56.32} & \textbf{46.99} & \underline{60.70} & \textbf{50.67} & \textbf{65.50} & \underline{62.50} & \textbf{60.84}\textsuperscript{\textcolor{ssradelta}{$+0.05$}} & \textbf{100.55} \\
    \bottomrule
  \end{tabularx}
  \endgroup
\end{table*}
% END TABLE: main_results

Because Selective Sibling Grafting is parameter-free, offline calibration fits strictly the scoring weights $\boldsymbol{\pi}$ and $\mathbf{w}$ on a frozen MLLM, preventing short-clip overfitting and eliminating online MLP overhead.
Calibration uses a verified-disjoint subset of LLaVA-Video-178K containing 1,627 questions across 668 training videos and 332 questions across 87 validation videos with zero benchmark overlap.
For each training instance, we compare a top-attributed host subset $\mathcal{K}^+$ against a boundary-perturbed equal-budget control subset $\mathcal{K}^-$ through their decision margins from \eqref{eq:margin}.
Following DPO~\citep{rafailov2023direct} with inverse temperature $\beta$, the counterfactual selection loss rewards host subsets preserving higher decision margins than matched-budget controls:
\begin{equation}
  \mathcal{L}_{\mathrm{DPO}} = \mathbb{E}\!\left[-\log \sigma\!\left(\beta\left(m(\mathcal{K}^+, q) - m(\mathcal{K}^-, q)\right)\right)\right].
  \label{eq:dpo-loss}
\end{equation}
To preserve the output distribution of the unpruned model, we augment the preference loss with a KL divergence penalty, yielding the joint calibration objective
\begin{equation}
  \mathcal{L} = \mathcal{L}_{\mathrm{DPO}} + \lambda_{\mathrm{KL}}\,\mathrm{KL}\!\left(p_{\mathrm{Full}} \,\|\, p_{\mathcal{K}^+}\right).
  \label{eq:csdpo}
\end{equation}
We further apply entropy regularization to the head weights $\boldsymbol{\pi}_c^{(\ell)}$ to discourage excessive concentration on a few attention heads.
% END SECTION: method

% BEGIN SECTION: experiments
\section{Experiments}
\label{sec:experiments}

\subsection{Experimental Setup}
\label{sec:setup}

\paragraph{Benchmarks and backbones.}
We evaluate across three video MLLM families: Qwen3-VL-8B~\citep{DBLP:journals/corr/abs-2511-21631} with 36 layers, LLaVA-Video-7B~\citep{DBLP:journals/tmlr/ZhangWLLMLL25} with 28 layers, and zero-shot InternVL2.5-8B~\citep{chen2024expanding} with 32 layers.
MCQA covers LongVideoBench~\citep{DBLP:conf/nips/WuLCL24}, Video-MME~\citep{DBLP:conf/cvpr/FuDLLRZWZSZCLLZ25}, and the seven multiple-choice tasks of MLVU~\citep{DBLP:conf/cvpr/0001S0WLXQYXZH025}, totaling 6,208 questions per backbone.
Fine-grained grounding and hallucination evaluation covers 2,713 frozen tasks spanning EventHallusion~\citep{eventhallusion} and VideoComp~\citep{DBLP:conf/cvpr/KimPMA25}.
All evaluation metric definitions and hyperparameter values are provided in the appendix.

\begin{figure*}[t]
  \centering
  \includegraphics[width=\textwidth]{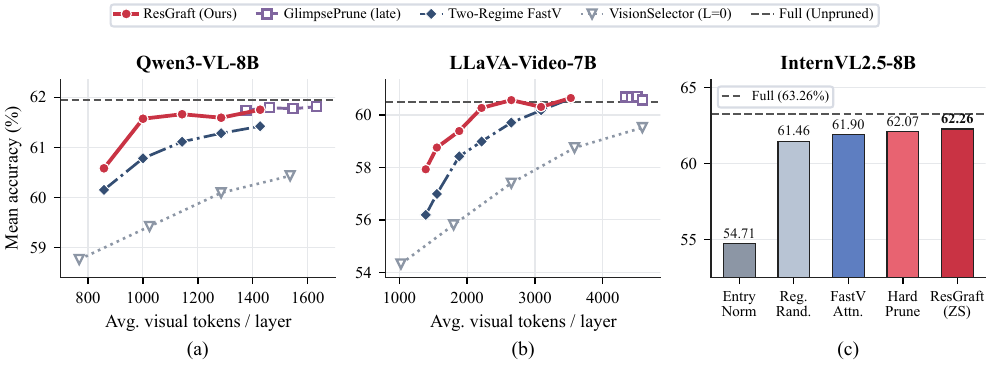}
  \caption{\textbf{Accuracy and compute Pareto frontier across three VLM architecture families.}
    Panels~a and~b plot multi-budget Pareto curves across 6,208 questions on 36-layer Qwen3-VL-8B with 169 weights and 28-layer LLaVA-Video-7B with 149 weights under uniform FlashAttention-2 SDPA kernels, sweeping ResGraft and Two-Regime FastV across five Stage-2 budgets on Qwen3-VL-8B and seven joint two-stage budgets on LLaVA-Video-7B against late-depth GlimpsePrune and entry-level VisionSelector at matched budgets.
    Panel~c demonstrates zero-shot cross-architecture transfer on InternVL2.5-8B across 6,208 questions with 67.2\% compute reduction.}
  \label{fig:pareto}
\end{figure*}

\paragraph{Baselines.} We compare ResGraft with the unpruned backbone and seven visual token compression methods spanning different pruning depths. At decoder entry, SToP~\citep{DBLP:conf/eccv/KimKMWMMP26} mitigates attention sinks, FlashVID~\citep{DBLP:conf/iclr/FanCXLJT26} combines diversity-aware selection with spatiotemporal merging, SURGE~\citep{DBLP:conf/iclr/TangEKMWC26} exploits visual surprise, EchoPrune~\citep{DBLP:journals/corr/abs-2605-10050} integrates query relevance with temporal reconstruction error, and VisionSelector~\citep{zhu2026visionselector} learns differentiable top-$K$ selection. Within the decoder, FastV~\citep{DBLP:conf/eccv/ChenZLBLZC24} ranks tokens using shallow-layer attention, while GlimpsePrune~\citep{zeng2026glimpseprune} learns late-layer pruning through glimpse attention.

\subsection{Performance}
\label{sec:accuracy}

\paragraph{Long-video accuracy and zero-shot transfer.} As shown in Table~\ref{tab:main-results}, ResGraft achieves the highest mean accuracy among the evaluated compression methods on both Qwen3-VL-8B and LLaVA-Video-7B while using 21.3\% and 42.2\% fewer visual token-layers than GlimpsePrune, respectively. Figure~\ref{fig:pareto}c shows that ResGraft transfers to InternVL2.5-8B without further calibration, retaining 98.42\% of the unpruned model's accuracy with 67.2\% fewer visual token-layers. These results indicate that aligning compression with early spatial consolidation and mid-decoder semantic convergence preserves long-video reasoning accuracy across distinct multimodal architectures.

% BEGIN TABLE: efficiency_results
\begin{table}[t]
  \centering
  \caption{\textbf{Efficiency analysis on LLaVA-Video-7B across 32 LongVideoBench videos under FlashAttention-2 SDPA.}
    ResGraft is compared with the unpruned backbone and GlimpsePrune across prefill FLOPs, visual KV-cache footprint, decode attention FLOPs, single-GPU latency, throughput, peak memory, and mean accuracy, with bold denoting the best result per row.}
  \label{tab:efficiency-results}
  \begingroup
  \definecolor{ssrarow}{gray}{0.92}
  \setlength{\tabcolsep}{4.5pt}
  \renewcommand{\arraystretch}{1.04}
  \resizebox{\columnwidth}{!}{%
  \begin{tabular}{@{}lrrr@{}}
    \toprule
    \textbf{Metric} & \textbf{LLaVA-Video-7B} & \textbf{GlimpsePrune} & \textbf{ResGraft} \\
    \midrule
    Prefill FLOPs, T$\downarrow$ & 98.02 & 73.18 & \textbf{44.14} \\
    Avg.\ Visual Tokens$\downarrow$ & 6,272.0 & 4,585.1 & \textbf{2,651.4} \\
    Visual KV Cache, MB$\downarrow$ & 343.0 & 250.8 & \textbf{145.0} \\
    Decode Visual Attn., M$\downarrow$ & 2,517.6 & 1,840.5 & \textbf{1,064.3} \\
    Mean Latency, ms$\downarrow$ & 796.76 & 626.69 & \textbf{556.69} \\
    P95 Latency, ms$\downarrow$ & 804.28 & 630.50 & \textbf{567.41} \\
    Throughput, QPS$\uparrow$ & 1.26 & 1.60 & \textbf{1.80} \\
    Peak GPU Memory, GiB$\downarrow$ & \textbf{16.24} & 31.43 & \textbf{16.24} \\
    \midrule
    \rowcolor{ssrarow}
    \textbf{Average Score, \%}$\uparrow$ & 60.51 & 60.79 & \textbf{60.84} \\
    \bottomrule
  \end{tabular}}
  \endgroup
\end{table}
% END TABLE: efficiency_results

\begin{figure}[t]
  \centering
  \includegraphics[width=\columnwidth]{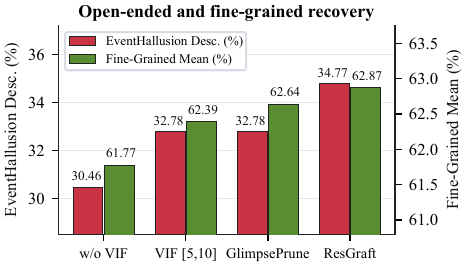}
  \caption{\textbf{Open-ended and fine-grained recovery under collinearity gating on Qwen3-VL-8B.}
    Collinearity gating recovers 4.31 points on EventHallusion Description from 30.46\% to 34.77\% and lifts the fine-grained mean across EventHallusion and VideoComp to 62.87\%, surpassing GlimpsePrune.}
  \label{fig:vif}
\end{figure}

\begin{figure*}[t]
  \centering
  \includegraphics[width=\textwidth]{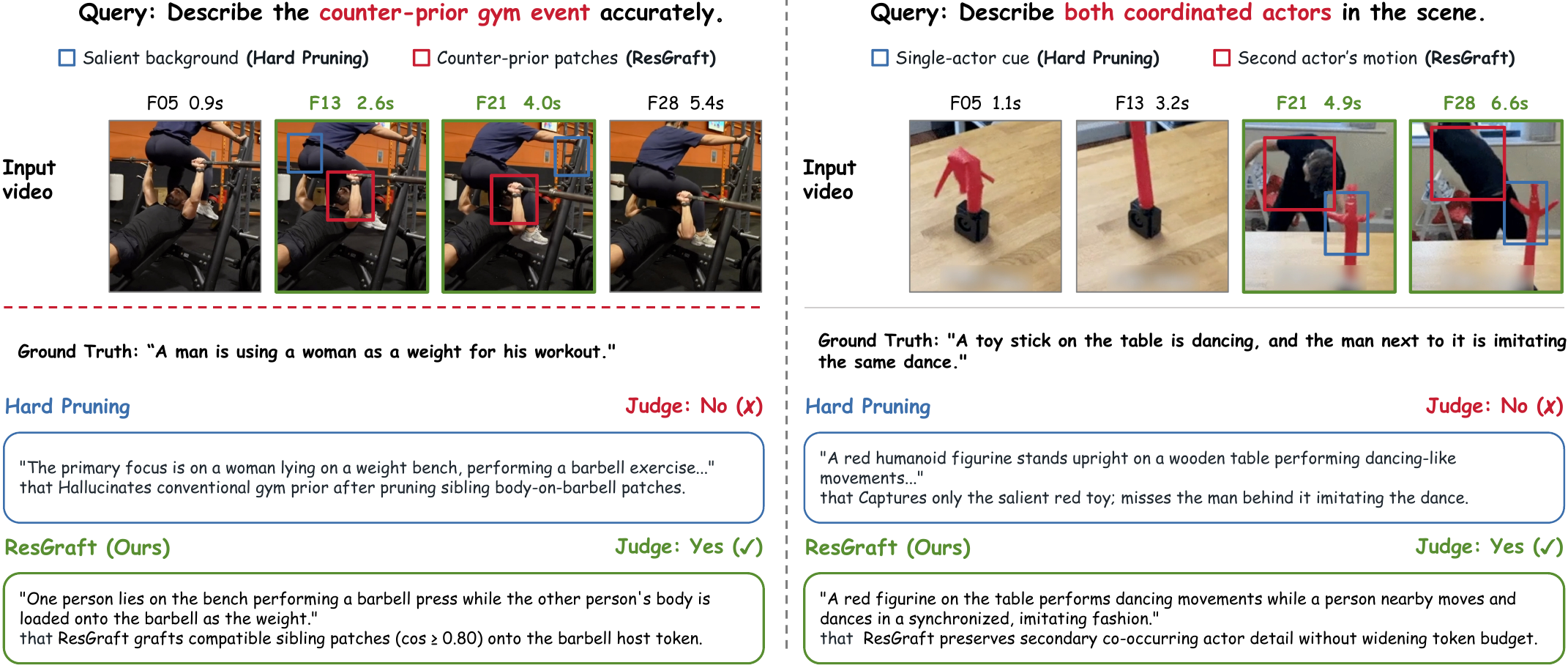}
  \caption{\textbf{Qualitative comparison of Hard Pruning and ResGraft on EventHallusion.}
    Under matched 32-frame inputs, 1,285 average visual tokens, greedy decoding, and the official Qwen4-Max judge, ResGraft grafts compatible sibling patches to recover counter-prior visual contact in Case~1 and secondary coordinated actor motion in Case~2 that hard pruning removes.}
  \label{fig:analysis}
\end{figure*}

\paragraph{Accuracy across compression budgets.} We vary the token budgets of both compression stages to examine how ResGraft balances accuracy and computational cost, as shown in Figures~\ref{fig:pareto}a and~\ref{fig:pareto}b. Across both backbones, ResGraft consistently outperforms Two-Regime FastV at matched budgets and achieves accuracy comparable to GlimpsePrune with fewer visual token-layers. On LLaVA-Video-7B, ResGraft matches GlimpsePrune's accuracy while reducing visual token-layers by 42.2\%. The advantage stems from early spatial consolidation, which reduces the number of tokens processed by intermediate layers while allowing semantic selection to take place later in the decoder. Complete results are provided in Appendix~\ref{app:pareto}.

\subsection{Serving Efficiency and Systems Analysis}
\label{sec:efficiency}

% BEGIN TABLE: fine_grained_results
\begin{table}[t]
  \centering
  \caption{\textbf{Fine-grained understanding and hallucination accuracy on Qwen3-VL-8B across 2,713 frozen tasks.}
    All EventHallusion descriptions are scored under greedy decoding with the fixed official Qwen4-Max judge, using the exact same single 169-parameter ResGraft checkpoint from Table~\ref{tab:main-results}.
    Bold and underlined values mark the best and second-best scores among the full compressed methods, excluding the two component-ablation rows.}
  \label{tab:fine-grained}
  \begingroup
  \definecolor{ssrarow}{gray}{0.92}
  \setlength{\tabcolsep}{3.6pt}
  \renewcommand{\arraystretch}{1.12}
  \resizebox{\columnwidth}{!}{%
  \begin{tabular}{@{}lcccccc@{}}
    \toprule
    \textbf{Method}
      & \multicolumn{2}{c}{\textbf{EventHallusion}}
      & \multicolumn{2}{c}{\textbf{VideoComp}}
      & \textbf{Avg.} & \textbf{Ret.} \\
    \cmidrule(lr){2-3}\cmidrule(lr){4-5}
    & Bin. & Desc. & Act. & YC & \% & \% \\
    \midrule
    Full, unpruned & 62.59 & 31.79 & 77.60 & 77.81 & 62.45 & 100.00 \\
    \midrule
    SToP$^{\dagger}$, $L{=}0$ & 61.12 & 29.47 & 75.57 & 76.86 & 60.76 & 97.29 \\
    SURGE, $L{=}0$ & 59.66 & 24.50 & 75.81 & 76.52 & 59.12 & 94.68 \\
    EchoPrune, $L{=}0$ & \underline{62.10} & 31.46 & 75.93 & 76.86 & 61.59 & 98.62 \\
    VisionSelector$^{\S}$, $L{=}0$ & \underline{62.10} & 29.14 & 76.29 & \textbf{77.72} & 61.31 & 98.18 \\
    GlimpsePrune$^{\S}$, $L{=}24$ & \textbf{62.35} & \underline{32.78} & \textbf{77.72} & \textbf{77.72} & \underline{62.64} & \underline{100.31} \\
    \midrule
    ResGraft, no VIF gate & 61.61 & 30.46 & 77.13 & 77.89 & 61.77 & 98.92 \\
    ResGraft, hard prune & 61.86 & 32.45 & 77.13 & 77.89 & 62.33 & 99.81 \\
    \rowcolor{ssrarow}
    \textbf{ResGraft (ours)} & 61.86 & \textbf{34.77} & \underline{77.13} & \textbf{77.72} & \textbf{62.87} & \textbf{100.67} \\
    \bottomrule
  \end{tabular}}
  \endgroup
\end{table}
% END TABLE: fine_grained_results

\paragraph{Compute, memory, and latency gains.} As shown in Table~\ref{tab:efficiency-results}, early spatial consolidation reduces the visual token load across intermediate and deep decoder layers, lowering prefill FLOPs by 55.0\% and visual KV-cache memory by 57.7\% relative to unpruned LLaVA-Video-7B. These savings translate into a 30.1\% reduction in mean latency and a 42.9\% increase in single-GPU throughput. Compared with GlimpsePrune, ResGraft reduces peak GPU memory by 48.3\% and P95 latency by 10.0\% at comparable accuracy. On Qwen3-VL-8B, ResGraft also achieves 18.2\% to 20.6\% higher two-replica throughput than GlimpsePrune across all three benchmarks, as detailed in Appendix~\ref{app:qwen-eff}.

\begin{table}[t]
  \centering
  \caption{\textbf{Zero-overlap collinearity separation across five benchmarks and two backbones under the standard VIF cutoff of 10.}
    Residual variance between question readout $s_q$ and answer-slot readout $s_{\mathrm{last}}$ separates open-ended EventHallusion Descriptions cleanly below 0.10 from every targeted question above 0.15 without tunable thresholds.}
  \label{tab:vif-sep}
  \begingroup
  \definecolor{ssrarow}{gray}{0.92}
  \renewcommand{\arraystretch}{1.05}
  \resizebox{\columnwidth}{!}{%
  \begin{tabular}{@{}lrrrr@{}}
    \toprule
    \textbf{Benchmark, Backbone} & \textbf{Mean $1{-}\rho_c^2$} & \textbf{VIF} & \textbf{Boundary} & \textbf{Gated} \\
    \midrule
    EventHallusion Binary, Qwen & 0.287 & 3.5 & min 0.153 & 0\% \\
    MLVU, Qwen & 0.301 & 3.3 & min 0.150 & 0\% \\
    LongVideoBench, Qwen & 0.545 & 1.8 & min 0.235 & 0\% \\
    Video-MME, Qwen & 0.566 & 1.8 & min 0.297 & 0\% \\
    \midrule
    MLVU, LLaVA & 0.468 & 2.1 & min 0.228 & 0\% \\
    Video-MME, LLaVA & 0.583 & 1.7 & min 0.326 & 0\% \\
    LongVideoBench, LLaVA & 0.605 & 1.7 & min 0.252 & 0\% \\
    \midrule
    \rowcolor{ssrarow}
    \textbf{EventHallusion Desc., Qwen} & \textbf{0.068} & \textbf{14.8} & \textbf{max 0.091} & \textbf{100\%} \\
    \bottomrule
  \end{tabular}}
  \endgroup
\end{table}

\paragraph{Impact of dynamic sequence lengths on serving efficiency.} To examine how changes in sequence length affect the latency gains from two-stage compression, we profile PyTorch SDPA on LongVideoBench with variable-length subtitles. We observe that cuDNN incurs a compilation overhead of 38--45\,ms for each previously unseen sequence length. This overhead disproportionately affects multi-stage pruning, as each compression boundary introduces a new sequence length. We therefore use FlashAttention-2 across all methods to ensure a consistent comparison. Under this setting, the reduction in visual token-layers achieved by ResGraft translates into lower end-to-end latency and higher throughput than late-depth pruning, showing the practical efficiency of two-stage compression.

% BEGIN TABLE: design_ablation
\begin{table*}[t]
  \centering
  \caption{\textbf{Component and design-choice ablations across Qwen3-VL-8B and LLaVA-Video-7B.}
    All variants are evaluated uniformly across 6,208 questions per backbone under FlashAttention-2 SDPA kernels.
    Columns $L_1$ and $L_2$ denote early spatial consolidation and mid-decoder semantic convergence, Scorer denotes token ranking via Random, Visual Norm, Scalar Attention, or $W_O$-Gram energy, Dual denotes dual RoPE-free and RoPE-present readouts, DPO denotes counterfactual calibration, and Graft and $\tau$-Gate denote sibling grafting and compatibility gating with Inv.\ gating below $\tau$.
    Tok Ratio reports the percentage of unpruned visual token-layers retained.}
  \label{tab:design-ablation}
  \begingroup
  \fontsize{7.7}{9.0}\selectfont
  \definecolor{ssrarow}{gray}{0.92}
  \setlength{\tabcolsep}{2.5pt}
  \renewcommand{\arraystretch}{1.00}
  \begin{tabular*}{\textwidth}{@{\extracolsep{\fill}}l*{14}{c}@{}}
    \toprule
    \textbf{ID} & $\boldsymbol{L_1}$ & $\boldsymbol{L_2}$ & \textbf{Scorer} & \textbf{Dual} & \textbf{DPO} & \textbf{Graft} & $\boldsymbol{\tau}$\textbf{-Gate}
      & \multicolumn{2}{c}{\textbf{Tok Ratio \%}}
      & \textbf{Qwen \%}
      & \multicolumn{4}{c}{\textbf{LLaVA-Video-7B \%}} \\
    \cmidrule(lr){9-10}\cmidrule(lr){11-11}\cmidrule(lr){12-15}
    & & & & & & & & Qwen & LLaVA & Avg. & LVB & VMME & MLVU & Avg. \\
    \midrule
    D01 & \xmark & \xmark & Norm & \xmark & \xmark & \xmark & \xmark & 66.4 & 42.3 & 61.24 & 55.95 & 59.33 & 64.90 & 60.06 \\
    D02 & \xmark & \cmark & $W_O$ & \cmark & \xmark & \xmark & \xmark & 73.8 & 64.1 & 61.90 & 55.27 & 60.41 & 65.27 & 60.32 \\
    \midrule
    D03 & \cmark & \cmark & Rand & \xmark & \xmark & \xmark & \xmark & 66.4 & 42.3 & 60.99 & 56.02 & 58.70 & 64.67 & 59.80 \\
    D04 & \cmark & \cmark & Norm & \xmark & \xmark & \xmark & \xmark & 66.4 & 42.3 & 60.98 & 56.02 & 59.41 & 64.99 & 60.14 \\
    D05 & \cmark & \cmark & Attn & \xmark & \xmark & \xmark & \xmark & 66.4 & 42.3 & 61.39 & 55.05 & 59.89 & 64.44 & 59.79 \\
    D06 & \cmark & \cmark & $W_O$ & \xmark & \xmark & \xmark & \xmark & 66.4 & 42.3 & 61.40 & 55.87 & 60.48 & 65.50 & 60.62 \\
    D08 & \cmark & \cmark & $W_O$ & \cmark & \xmark & \xmark & \xmark & 66.4 & 42.3 & 61.59 & 55.42 & 60.48 & 65.64 & 60.51 \\
    C01 & \cmark & \cmark & $W_O$ & \cmark & \cmark & \xmark & \xmark & 66.4 & 42.3 & 61.64 & 55.80 & 60.63 & \textbf{65.68} & 60.70 \\
    C02 & \cmark & \cmark & $W_O$ & \cmark & \cmark & \cmark & \xmark & 66.4 & 42.3 & 61.60 & 55.65 & 60.70 & 65.22 & 60.52 \\
    C04 & \cmark & \cmark & $W_O$ & \cmark & \cmark & \cmark & Inv. & 66.4 & 42.3 & 61.68 & 56.02 & 60.56 & 65.32 & 60.63 \\
    \rowcolor{ssrarow}
    \textbf{ResGraft (ours)} & \cmark & \cmark & $\boldsymbol{W_O}$ & \cmark & \cmark & \cmark & \cmark & \textbf{66.4} & \textbf{42.3} & \textbf{61.73} & \textbf{56.17} & \textbf{60.78} & 65.55 & \textbf{60.83} \\
    \bottomrule
  \end{tabular*}
  \endgroup
\end{table*}
% END TABLE: design_ablation
\subsection{Fine-Grained Understanding and Hallucination}
\label{sec:fine-grained}

Open-ended video description tests whether compression preserves the fine-grained visual evidence needed to distinguish observed events from plausible alternatives suggested by language priors. As shown in Table~\ref{tab:fine-grained}, ResGraft achieves the highest mean accuracy of 62.87\% across EventHallusion and VideoComp using the same checkpoint as in Table~\ref{tab:main-results}. On EventHallusion Description, ResGraft reaches 34.77\% accuracy, exceeding GlimpsePrune and unpruned decoding by 1.99 and 2.98 percentage points, respectively. Disabling the collinearity gate reduces description accuracy by 4.31 percentage points, as shown in Figure~\ref{fig:vif}, while replacing selective grafting with hard pruning reduces it by 2.32 points. These results suggest that suppressing redundant attention signals and preserving complementary visual details both contribute to more faithful open-ended descriptions.

\subsection{Qualitative Analysis}
\label{sec:qualitative}

Figure~\ref{fig:analysis} compares ResGraft with its hard-pruning variant on two EventHallusion examples under identical token budgets. In Case~1, hard pruning leads the model to describe a conventional bench press. By preserving contact cues along the barbell, ResGraft correctly identifies that one person is lifting another as the weight. In Case~2, hard pruning captures only the dancing figurine, whereas ResGraft also recognizes the person imitating its movements. These examples illustrate how selective grafting preserves complementary visual cues essential for identifying unusual events and coordinated actions without increasing the token budget.
% END SECTION: experiments

% BEGIN SECTION: ablation
\section{Ablation Study}
\label{sec:ablation}

Table~\ref{tab:design-ablation} isolates how compression timing, residual-write attribution, and selective grafting contribute to ResGraft's accuracy and efficiency across all 6,208 questions per backbone under uniform FlashAttention-2 kernels.

\paragraph{Two-regime compression.} Early spatial consolidation reduces the cost of propagating redundant visual tokens across intermediate decoder layers. Under identical attribution, adding the early compression stage from D02 to D08 cuts visual token-layers by 10.0\% on Qwen3-VL-8B and 34.0\% on LLaVA-Video-7B while maintaining accuracy. At matched token-layer budgets, ResGraft surpasses entry-level pruning in D01 by 0.49 and 0.77 percentage points, respectively. These results demonstrate the advantage of removing spatial redundancy early while deferring semantic selection until cross-frame context stabilizes in intermediate layers.

\paragraph{Residual-write attribution and calibration.} Under matched compression budgets, $W_O$-Gram attribution in D06 consistently outperforms random selection in D03, visual norm ranking in D04, and scalar attention in D05 across both backbones. The gain over scalar attention reaches 0.83 percentage points on LLaVA-Video-7B, demonstrating the importance of measuring each token's projected write magnitude into the residual stream. Adding the RoPE-free readout in D08 complements position-aware attention with content-based alignment, raising Qwen3-VL-8B accuracy from 61.40\% to 61.59\%. Counterfactual DPO calibration in C01 further improves both backbones by learning to weight these complementary readouts according to their direct contributions to the target answer margin.

\paragraph{Selective sibling grafting.} The effectiveness of grafting depends directly on geometric compatibility between discarded tokens and retained hosts. Blind grafting in C02 degrades accuracy relative to hard pruning in C01 across both backbones, indicating that merging unrelated features dilutes relevant visual evidence. Selective grafting achieves the highest accuracy among all four strategies, outperforming inverted grafting in C04 that favors low-similarity tokens. Across 12,416 pooled evaluations, paired McNemar tests confirm statistically significant gains over both blind grafting with $p$ equal to 0.0022 and hard pruning with $p$ equal to 0.0265, confirming the benefit of consolidating compatible siblings while excluding incompatible distractors.

\paragraph{Collinearity gating and visual grounding.} As shown in Table~\ref{tab:vif-sep}, the answer-slot readout provides complementary evidence for targeted questions yet becomes strongly collinear with the prompt readout during open-ended description. Suppressing this redundant readout via the collinearity gate improves EventHallusion Description accuracy by 4.31 percentage points in Figure~\ref{fig:vif}, while selective grafting adds 2.32 points over hard pruning in Table~\ref{tab:fine-grained}. Together, these mechanisms strengthen visual grounding by preventing collinear attribution from dominating token selection while retaining subtle visual cues essential for faithful event descriptions.
% END SECTION: ablation

% BEGIN SECTION: conclusion
\section{Conclusion}
\label{sec:conclusion}
We propose ResGraft, a unified visual token compression framework for long-video MLLMs that resolves both the depth-timing trade-off and the cut-token handling trade-off without auxiliary descriptor networks.
By aligning compression with early spatial consolidation and mid-decoder semantic convergence, scoring visual tokens through compact counterfactual-calibrated output-projection Gram attribution guarded by a zero-hyperparameter collinearity gate, and grafting compatible patches onto retained hosts while hard-pruning distractors, ResGraft preserves fine visual grounding at substantially reduced decoder compute.
Across five benchmarks and three model families, ResGraft leads all evaluated compressed baselines in reasoning accuracy and open-ended hallucination resistance while accelerating serving throughput and reducing memory usage.
% END SECTION: conclusion

\clearpage
% BEGIN SECTION: statements
\section*{AI Use Statement}
Large Language Models were used solely for writing assistance, including language polishing, grammar correction, and stylistic refinement.
All technical ideas, experimental designs, implementations, and analyses in this work are original contributions of the authors.

\section*{Impact Statement}
This paper presents work whose goal is to advance the field of machine learning by improving the computational efficiency and visual faithfulness of long-video multimodal models.
There are many potential societal consequences of our work, none of which we feel must be specifically highlighted here.
% END SECTION: statements

\bibliography{references}
\bibliographystyle{icml2027}

\clearpage
\appendix
\input{appendix/appendix.tex}
\end{document}

%% file: appendix/appendix.tex
% Supplementary Material for ResGraft (ICML).
\definecolor{ssrarow}{gray}{0.92}
\definecolor{ssradelta}{RGB}{60,70,210}
\flushbottom
\setlength{\parskip}{4.0pt plus 1.5pt minus 1pt}
\setcounter{topnumber}{4}
\setcounter{dbltopnumber}{2}
\setcounter{totalnumber}{6}
\renewcommand{\topfraction}{0.88}
\renewcommand{\dbltopfraction}{0.85}
\renewcommand{\textfraction}{0.08}
\renewcommand{\floatpagefraction}{0.75}
\renewcommand{\dblfloatpagefraction}{0.80}
\setlength{\textfloatsep}{7.5pt plus 2pt minus 2pt}
\setlength{\dbltextfloatsep}{7.5pt plus 2pt minus 2pt}
\makeatletter
\setlength{\@fptop}{0pt}
\setlength{\@dblfptop}{0pt}
\setlength{\@dblfpsep}{10pt}
\setlength{\@dblfpbot}{0pt plus 1fil}
\@ifundefined{raggedend}{}{\raggedend}
\makeatother
\setcounter{algorithm}{0}
\renewcommand{\thealgorithm}{S\arabic{algorithm}}
\renewcommand{\theHalgorithm}{appendix.\arabic{algorithm}}
\providecommand{\theHtable}{}
\providecommand{\theHfigure}{}
\renewcommand{\theHtable}{appendix.\arabic{table}}
\renewcommand{\theHfigure}{appendix.\arabic{figure}}

\section{Evaluation Metrics and Serving Protocols}
\label{app:metrics}

This appendix documents the evaluation definitions, inference procedure, calibration details, serving benchmarks, representation and attribution analyses, Pareto sweeps, hyperparameter stability curves, and sub-task breakdowns supporting the main text.

\subsection{Accuracy, Retention, and Decoding}
\label{app:accuracy-metrics}

\paragraph{Accuracy and subset aggregation.}
For any evaluation split $\mathcal{S}$ with ground-truth labels $y_i$ and predictions $\hat{y}_i$, question-level accuracy is defined as
\begin{equation}
  A(\mathcal{S}) = \frac{1}{|\mathcal{S}|}\sum_{i \in \mathcal{S}}\mathbf{1}\!\left[\hat{y}_i = y_i\right],
  \label{eq:acc-metric}
\end{equation}
and reported as a percentage across all tables and figures.
LongVideoBench Longest evaluates the predefined 3,600-second duration subset containing 564 questions, Video-MME Long evaluates the long-duration subset containing 900 questions, and MLVU Macro averages unweighted accuracy equally across all seven multiple-choice tasks spanning 2,171 questions after standard exclusion of the same three malformed records across every method.
Avg.\ denotes the unweighted arithmetic mean of the three benchmark Overall scores in Table~\ref{tab:main-results} or the four task accuracies in Table~\ref{tab:fine-grained}, while Ret.\ normalizes this mean by the corresponding unpruned reference expressed as a percentage.

\paragraph{Decoding and judging.}
On LongVideoBench, Video-MME, and MLVU, every method selects the legal answer option carrying the highest model logit under identical prompts and option orders.
On EventHallusion and VideoComp, every method runs greedy autoregressive decoding at batch size one for up to 1,024 generated tokens with exact KV-cache compaction and the fixed official Qwen4-Max judge applied uniformly to all generated descriptions.

\subsection{Serving Timing and Kernel Protocol}
\label{app:kernel-protocol}

\paragraph{Isolated two-replica timing.}
Table~\ref{tab:app-qwen-eff} benchmarks Qwen3-VL-8B in BF16 across two isolated GPU replicas while the remaining six GPUs stay idle and verified by continuous NVML monitoring.
Each benchmark replays 256 frozen videos with predecoded 32-frame RGB inputs across two runs with reversed method order.
Throughput divides total completed requests across both replicas by the shared wall-clock interval, E2E measures P95 latency from request admission to answer logits, GPU measures P95 GPU service latency from RGB delivery to logits, and Mem reports peak allocated PyTorch memory in GiB.

\paragraph{SDPA kernel consistency.}
Official Table~\ref{tab:main-results} accuracy results follow the standard benchmark protocol under PyTorch default SDPA dispatch.
Because variable-length prompts trigger cuDNN SDPA dynamic-graph compilation stalls during multi-regime serving as analyzed in Section~\ref{sec:efficiency}, all serving timings in Tables~\ref{tab:efficiency-results} and~\ref{tab:app-qwen-eff} together with all multi-budget Pareto, design-replacement, and sensitivity sweeps in Figure~\ref{fig:pareto}, Table~\ref{tab:design-ablation}, and Figure~\ref{fig:app-sensitivity} uniformly enforce PyTorch FlashAttention-2 SDPA across every method.
BF16 reduction-order differences shift all methods by approximately 0.1 to 0.2 percentage points while preserving relative rankings and Pareto dominance across budgets.

\section{Inference Algorithm, Calibration, and Parameter Audit}
\label{app:algorithms}

\subsection{Two-Regime Inference Procedure}
\label{app:alg-proc}

Algorithm~\ref{alg:ssra} specifies two-regime ResGraft inference on a frozen MLLM.
At initialization, symmetric per-head Gram matrices $G_h^{(\ell)}$ of output-projection slices $W_{O,h}^{(\ell)}$ are precomputed once at zero-indexed boundaries $L_1$ and $L_2$, evaluating the exact write norm of grouped-query values $\mathbf{v}_{h,i}^{(\ell)}$ in \eqref{eq:wo-energy} via a compact quadratic form without full-dimension online projections.
Blocks before $L_1$ process all $N_0$ tokens, while coinciding boundaries recover single-depth pruning.
At each boundary $s$, ResGraft computes RoPE-present energy $\mathbf{E}_{\mathrm{rp}}^{(\ell)}$, RoPE-free energy $\mathbf{E}_{\mathrm{rf}}^{(\ell)}$, and the $L_2$ answer-slot readout $\mathbf{E}_{\mathrm{last}}^{(L_2)}$ gated by \eqref{eq:vif-gate}.
Reserving fraction $\rho$ of budget $B_s$ evenly across temporal groups enforces a per-frame floor while allocating the remainder globally to event-dense frames, followed by sibling grafting onto $\mathcal{K}_s$ and chronological state and KV-cache compaction preserving native rotary IDs.

\begin{algorithm}[t]
  \caption{ResGraft Two-Regime Inference}
  \label{alg:ssra}
  \begin{algorithmic}
    \STATE {\bfseries Input:} Frozen $L$-layer MLLM with precomputed Gram matrices $\{G_h^{(\ell)}\}$, visual tokens $N_0$, prompt $\mathcal{Q}$, schedule $(L_1,B_1),(L_2,B_2)$, grafting parameters $(\tau,\gamma)$, floor $\rho$, learned scoring weights $(\boldsymbol{\pi}, \mathbf{w})$.
    \STATE Initialize hidden states $\mathbf{H}^{(0)}$ with native position IDs $\mathbf{P}^{(0)}$ and KV cache.
    \FOR{$\ell = 0$ {\bfseries to} $L{-}1$}
      \IF{$\ell \in \{L_1, L_2\}$}
        \STATE Compute dual RoPE-present $\mathbf{E}_{\mathrm{rp}}$ and RoPE-free $\mathbf{E}_{\mathrm{rf}}$ energies via precomputed $\{G_h^{(\ell)}\}$ in \eqref{eq:wo-energy}, additionally extracting $\mathbf{E}_{\mathrm{last}}$ at $L_2$.
        \STATE Aggregate Soft-OR scores via \eqref{eq:soft-or}, evaluate gate $g_{\mathrm{VIF}}$ via \eqref{eq:vif-gate} at $L_2$, and compute unified attribution scores via \eqref{eq:s2-score}.
        \STATE Select host set $\mathcal{K}_s$ of size $B_s$ respecting per-frame floor $\rho$, and form cut set $\mathcal{D}_s$.
        \STATE For each $j \in \mathcal{D}_s$, locate nearest host $k^*(j)$ via \eqref{eq:nn}, compute weight $w_j$ via \eqref{eq:graft-weight}, and update hosts via \eqref{eq:ssra}.
        \STATE Gather retained hidden states and native position IDs, compacting the KV cache in chronological order.
      \ENDIF
      \STATE Advance through decoder block $\ell$ to obtain $\mathbf{H}^{(\ell+1)}$.
    \ENDFOR
    \STATE {\bfseries Return:} Output logits or autoregressive tokens.
  \end{algorithmic}
\end{algorithm}

\subsection{Calibration Data, Optimization, and Parameter Audit}
\label{app:calib-audit}

We calibrate the compact scoring weights $\boldsymbol{\pi}$ and $\mathbf{w}$ on an isolated, verified-disjoint subset of LLaVA-Video-178K containing 1,627 questions across 668 training videos and 332 questions across 87 validation videos, sharing zero video overlap with LongVideoBench, Video-MME, MLVU, EventHallusion, or VideoComp.
We optimize \eqref{eq:csdpo} using AdamW for three epochs with cosine learning-rate decay over frozen BF16 backbones, setting learning rates to 0.002 for scalar fusion weights and 0.005 for simplex head logits while selecting checkpoints strictly by validation margin penalized by validation KL divergence.

Table~\ref{tab:app-params} audits exact trainable parameter counts from saved checkpoints.
Stage~1 uses two $H$-head Soft-OR simplices and four scalar weights, whereas Stage~2 adds three $H$-head simplices and five scalar weights covering priors $z_0$ and $z_1$, dual readouts $s_{\mathrm{rf}}$ and $s_{\mathrm{rp}}$, and gated answer-slot readout $s_{\mathrm{last}}$.
Linear scaling in $H$ without auxiliary MLPs yields strictly 169 parameters on 32-head Qwen3-VL-8B and 149 on 28-head LLaVA-Video-7B, over five orders of magnitude fewer than GlimpsePrune and VisionSelector.

\begin{table}[t]
  \centering
  \caption{\textbf{Exact trainable parameter audit from saved checkpoints across both calibrated backbones.}
    Parameter counts are verified directly from stored checkpoint tensors for GlimpsePrune, VisionSelector, and ResGraft.
    Reduction reports the parameter compression factor relative to late-depth GlimpsePrune, with bold highlighting the compact simplex weights of ResGraft.}
  \label{tab:app-params}
  \begingroup
  \resizebox{\columnwidth}{!}{%
  \begin{tabular}{@{}lrrrr@{}}
    \toprule
    \textbf{Method} & \multicolumn{2}{c}{\textbf{Qwen3-VL-8B}} & \multicolumn{2}{c}{\textbf{LLaVA-Video-7B}} \\
    \cmidrule(lr){2-3}\cmidrule(lr){4-5}
    & Params & Reduction & Params & Reduction \\
    \midrule
    GlimpsePrune & 26,125,825 & $1.0\times$ & 22,144,513 & $1.0\times$ \\
    VisionSelector & 16,781,312 & $1.6\times$ & 12,848,640 & $1.7\times$ \\
    \rowcolor{ssrarow}
    \textbf{ResGraft} & \textbf{169} & $\mathbf{154{,}591\times}$ & \textbf{149} & $\mathbf{148{,}621\times}$ \\
    \bottomrule
  \end{tabular}}
  \endgroup
\end{table}

\subsection{Hyperparameter Settings}
\label{app:hyperparams}

Table~\ref{tab:app-hparams} summarizes all concrete numerical values assigned to the symbolic parameters defined in Section~\ref{sec:method} across all three evaluated MLLM families.
For the two-regime schedule, Regime~1 runs after early spatial blocks at layer 3 on Qwen3-VL-8B with intermediate budget $B_1$ set to 1,536, and at layer 4 on LLaVA-Video-7B and InternVL2.5-8B with $B_1$ set to 3,072.
Regime~2 runs universally at layer 16 with final budget $B_2$ fixed at 1,024, reducing average visual token-layers $\bar{N}_{\mathrm{reg}}$ to 1,284.9 on Qwen3-VL-8B, 2,651.4 on LLaVA-Video-7B, and 2,688.0 on InternVL2.5-8B.
For attribution and gating, the logarithmic floor $\varepsilon$ in \eqref{eq:soft-or} is fixed at $10^{-9}$, the standard regression collinearity threshold $\kappa_{\mathrm{VIF}}$ in \eqref{eq:vif-gate} is fixed at 10 without tuning so residual variance below 0.10 disables the answer-slot readout, and the elastic per-frame floor fraction $\rho$ is set to 0.30 uniformly during evaluation.
For Selective Sibling Grafting, compatibility threshold $\tau$ and gain $\gamma$ are set to 0.80 and 0.70 on Qwen3-VL-8B, and to 0.75 and 0.65 on LLaVA-Video-7B and InternVL2.5-8B.
For offline counterfactual calibration in \eqref{eq:dpo-loss} and \eqref{eq:csdpo}, inverse temperature $\beta$ equals 4.0, KL weight $\lambda_{\mathrm{KL}}$ equals 0.8, and simplex entropy regularization weight equals 0.015 across three AdamW epochs with cosine decay from learning rates 0.002 on scalar weights and 0.005 on head simplex logits.

\begin{table}[t]
  \centering
  \caption{\textbf{Concrete ResGraft hyperparameter settings across all evaluated MLLM backbones.}
    The three blocks summarize backbone schedule dimensions, residual-write attribution and sibling grafting parameters, and offline counterfactual DPO calibration settings.
    InternVL2.5-8B transfers zero-shot without calibration.}
  \label{tab:app-hparams}
  \begingroup
  \renewcommand{\arraystretch}{0.92}
  \resizebox{\columnwidth}{!}{%
  \begin{tabular}{@{}llccc@{}}
    \toprule
    \textbf{Param.} & \textbf{Role} & \textbf{Qwen3-VL-8B} & \textbf{LLaVA-Video-7B} & \textbf{InternVL2.5-8B} \\
    \midrule
    $L$ & Decoder layers & 36 & 28 & 32 \\
    $H$ & Query attention heads & 32 & 28 & 32 \\
    $N_0$ & Input visual tokens & 1,936 & 6,272 & 8,192 \\
    $L_1$ & Regime-1 boundary layer & 3 & 4 & 4 \\
    $B_1$ & Regime-1 token budget & 1,536 & 3,072 & 3,072 \\
    $L_2$ & Regime-2 boundary layer & 16 & 16 & 16 \\
    $B_2$ & Regime-2 token budget & 1,024 & 1,024 & 1,024 \\
    $\bar{N}_{\mathrm{reg}}$ & Avg.\ tokens per layer & 1,284.9 & 2,651.4 & 2,688.0 \\
    \midrule
    $\varepsilon$ & Soft-OR log floor & $10^{-9}$ & $10^{-9}$ & $10^{-9}$ \\
    $\kappa_{\mathrm{VIF}}$ & Collinearity VIF cutoff & 10 & 10 & 10 \\
    $\rho$ & Per-frame floor ratio & 0.30 & 0.30 & 0.30 \\
    $\tau$ & Grafting threshold & 0.80 & 0.75 & 0.75 \\
    $\gamma$ & Grafting weight gain & 0.70 & 0.65 & 0.65 \\
    \midrule
    $\beta$ & DPO inverse temp. & 4.0 & 4.0 & Zero-shot \\
    $\lambda_{\mathrm{KL}}$ & Calibration KL weight & 0.8 & 0.8 & Zero-shot \\
    Reg. & Simplex entropy weight & 0.015 & 0.015 & Zero-shot \\
    Epochs & AdamW training epochs & 3 & 3 & Zero-shot \\
    $\mathrm{lr}_{\mathbf{w}}$ & Scalar weight LR & 0.002 & 0.002 & Zero-shot \\
    $\mathrm{lr}_{\boldsymbol{\pi}}$ & Head simplex LR & 0.005 & 0.005 & Zero-shot \\
    \bottomrule
  \end{tabular}}
  \endgroup
\end{table}

\section{Qwen3-VL-8B Isolated Two-Replica Serving Efficiency}
\label{app:qwen-eff}

Table~\ref{tab:app-qwen-eff} reports isolated two-replica serving efficiency on Qwen3-VL-8B in BF16 across 256 frozen videos per benchmark under uniform FlashAttention-2 SDPA with zero NVML isolation errors across rounds.
Relative to the unpruned 36-layer Qwen3-VL-8B backbone, ResGraft cuts decoder prefill FLOPs by 33.1\% from 29.20 to 19.54\,TFLOPs and shrinks BF16 visual KV-cache size by 33.6\% from 272.2 to 180.7\,MB.
By replacing GlimpsePrune's 26.1M auxiliary descriptor network with 169 simplex weights and completing semantic compaction at layer 16 instead of layer 24, ResGraft raises isolated throughput over GlimpsePrune by 18.2\% on LongVideoBench, 20.6\% on Video-MME, and 19.2\% on MLVU while achieving the lowest P95 GPU service latency of 193.31 to 194.87\,ms in the lowest peak memory tier.

\begin{table*}[t]
  \centering
  \caption{\textbf{Isolated two-replica serving efficiency on Qwen3-VL-8B under uniform FlashAttention-2 SDPA.}
    Measurements cover 256 frozen videos per benchmark across two isolated GPU replicas with six idle GPUs, averaged over two reversed rounds.
    QPS reports throughput in requests per second, E2E and GPU report P95 request and GPU service latencies in milliseconds, and Mem reports peak allocated VRAM in GiB, with bold and underlined values marking the top two scores.}
  \label{tab:app-qwen-eff}
  \begingroup
  \fontsize{7.8}{9.4}\selectfont
  \definecolor{ssrarow}{gray}{0.92}
  \setlength{\tabcolsep}{3.0pt}
  \renewcommand{\arraystretch}{1.08}
  \begin{tabularx}{\textwidth}{@{}l*{12}{>{\centering\arraybackslash}X}@{}}
    \toprule
    \textbf{Method, Qwen3-VL-8B}
      & \multicolumn{4}{c}{\textbf{LongVideoBench}}
      & \multicolumn{4}{c}{\textbf{Video-MME}}
      & \multicolumn{4}{c}{\textbf{MLVU}} \\
    \cmidrule(lr){2-5}\cmidrule(lr){6-9}\cmidrule(lr){10-13}
    & QPS$\uparrow$ & E2E$\downarrow$ & GPU$\downarrow$ & Mem$\downarrow$
    & QPS$\uparrow$ & E2E$\downarrow$ & GPU$\downarrow$ & Mem$\downarrow$
    & QPS$\uparrow$ & E2E$\downarrow$ & GPU$\downarrow$ & Mem$\downarrow$ \\
    \midrule
    EchoPrune, $L{=}0$ & \textbf{16.17} & \textbf{680.64} & \underline{208.24} & \textbf{16.80} & \textbf{16.38} & \textbf{668.74} & \underline{215.75} & \textbf{16.80} & \textbf{16.55} & \textbf{658.75} & \underline{214.16} & \textbf{16.80} \\
    GlimpsePrune, $L{=}24$ & 12.77 & 822.80 & 231.58 & 16.95 & 12.75 & 818.27 & 246.72 & 16.95 & 12.89 & 813.51 & 251.16 & 16.95 \\
    \rowcolor{ssrarow}
    \textbf{ResGraft (ours)} & \underline{15.09} & \underline{708.05} & \textbf{193.31} & \underline{16.81} & \underline{15.38} & \underline{683.90} & \textbf{194.22} & \textbf{16.80} & \underline{15.36} & \underline{692.76} & \textbf{194.87} & \textbf{16.80} \\
    \bottomrule
  \end{tabularx}
  \endgroup
\end{table*}

\begin{table*}[t]
  \centering
  \caption{\textbf{Intermediate hidden-state fidelity across 192 stratified videos under matched visual token budgets.}
    All compressed variants share identical two-regime token budgets on Qwen3-VL-8B and LLaVA-Video-7B, reporting final-layer hidden-state Euclidean drift $h_{\ell_2}$, correct-answer decision margin, downstream attention entropy, output KL divergence relative to unpruned decoding, and accuracy.
    Bold marks the best compressed result per metric, with gray shading highlighting ResGraft.}
  \label{tab:app-mech}
  \begingroup
  \fontsize{7.8}{9.4}\selectfont
  \setlength{\tabcolsep}{3.5pt}
  \begin{tabularx}{\textwidth}{@{}l*{8}{>{\centering\arraybackslash}X}@{}}
    \toprule
    \textbf{Variant}
      & \multicolumn{4}{c}{\textbf{Qwen3-VL-8B}}
      & \multicolumn{4}{c}{\textbf{LLaVA-Video-7B}} \\
    \cmidrule(lr){2-5}\cmidrule(lr){6-9}
    & $h_{\ell_2}$ Drift$\downarrow$ & Margin$\uparrow$ & Attn.\ Ent.$\downarrow$ & KL$\downarrow$
    & $h_{\ell_2}$ Drift$\downarrow$ & Margin$\uparrow$ & KL$\downarrow$ & Acc.\ \%$\uparrow$ \\
    \midrule
    Unpruned Full & 0.000 & 2.262 & 0.4507 & 0.0000 & 0.00 & 1.067 & 0.0000 & 61.98 \\
    Hard Pruning & 2.629 & 2.262 & 0.4406 & 0.0087 & 4.13 & 0.946 & 0.0161 & 60.94 \\
    Blind Grafting & 2.647 & 2.266 & 0.4460 & 0.0077 & 4.22 & 0.951 & 0.0157 & 60.94 \\
    Random-Neighbor Control & 2.685 & 2.272 & 0.4400 & 0.0085 & 4.30 & 0.949 & 0.0171 & 60.94 \\
    Inverted Grafting & 2.628 & 2.266 & 0.4402 & 0.0089 & 4.07 & 0.948 & 0.0152 & 60.94 \\
    \rowcolor{ssrarow}
    \textbf{ResGraft} & \textbf{2.563} & \textbf{2.274} & \textbf{0.4405} & 0.0082 & \textbf{4.13} & \textbf{0.954} & 0.0157 & \textbf{61.46} \\
    \bottomrule
  \end{tabularx}
  \endgroup
\end{table*}

\begin{table*}[t]
  \centering
  \caption{\textbf{Exact first-order Taylor causal attribution alignment across compression boundaries and backbones.}
    Each scorer is compared against exact answer-margin gradients via frozen-decoder backpropagation at compression boundaries $L_1$ and $L_2$.
    Metrics report Spearman correlation $\rho$ and Top-25\% causal recall, with bold marking the strongest Stage-2 alignment per backbone.}
  \label{tab:app-taylor}
  \begingroup
  \fontsize{7.8}{9.4}\selectfont
  \setlength{\tabcolsep}{3.5pt}
  \begin{tabularx}{\textwidth}{@{}l*{8}{>{\centering\arraybackslash}X}@{}}
    \toprule
    \textbf{Attribution Scorer}
      & \multicolumn{2}{c}{\textbf{Qwen3-VL-8B, $L_1$}}
      & \multicolumn{2}{c}{\textbf{Qwen3-VL-8B, $L_2$}}
      & \multicolumn{2}{c}{\textbf{LLaVA-Video-7B, $L_1$}}
      & \multicolumn{2}{c}{\textbf{LLaVA-Video-7B, $L_2$}} \\
    \cmidrule(lr){2-3}\cmidrule(lr){4-5}\cmidrule(lr){6-7}\cmidrule(lr){8-9}
    & $\rho$ & Top-25\% & $\rho$ & Top-25\% & $\rho$ & Top-25\% & $\rho$ & Top-25\% \\
    \midrule
    Visual Norm & $-0.090$ & 23.79\% & $-0.100$ & 22.55\% & $-0.132$ & 21.30\% & $-0.136$ & 20.48\% \\
    Scalar Attention & $+0.089$ & 31.59\% & $+0.418$ & 45.62\% & $+0.160$ & 33.21\% & $+0.488$ & 51.52\% \\
    Gram RoPE-Only & $-0.012$ & 28.68\% & $+0.404$ & 45.66\% & $+0.044$ & 28.11\% & $+0.460$ & 49.48\% \\
    Gram Dual Zero-Shot & $-0.005$ & 29.31\% & $\mathbf{+0.418}$ & \textbf{46.42\%} & $+0.057$ & 28.79\% & $+0.457$ & 48.85\% \\
    \rowcolor{ssrarow}
    \textbf{ResGraft} & $-0.007$ & 29.24\% & $+0.415$ & 45.47\% & $+0.054$ & 28.67\% & $\mathbf{+0.510}$ & \textbf{52.31\%} \\
    \bottomrule
  \end{tabularx}
  \endgroup
\end{table*}

\section{Decoder Phase and Hidden Fidelity}
\label{app:mechanisms}
\label{app:mech-hidden}

\begin{figure*}[t]
  \centering
  \includegraphics[width=\textwidth]{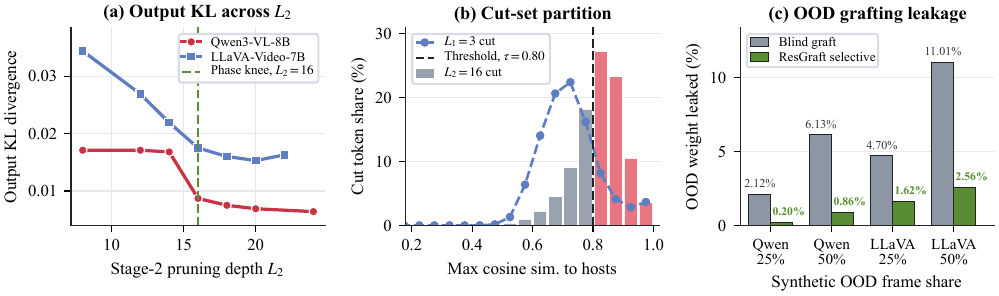}
  \caption{\textbf{Decoder phase transition, cut-set partition, and OOD grafting analysis.}
    Panel~a tracks output KL divergence relative to unpruned decoding across Stage-2 pruning depths on Qwen3-VL-8B and LLaVA-Video-7B, where lower values reflect closer output fidelity and reveal a convergence knee at layer 16.
    Panel~b shows Stage-1 and Stage-2 cut-set cosine similarity distributions on Qwen3-VL-8B partitioned by compatibility threshold $\tau$.
    Panel~c compares synthetic OOD distractor weight leaked into true-video hosts under blind grafting with $\tau$ set to $-1$ and ResGraft selective grafting, where lower leakage reflects stronger distractor rejection.}
  \label{fig:mechanisms}
\end{figure*}

Figure~\ref{fig:mechanisms}a tracks output KL divergence relative to unpruned decoding across 192 videos while sweeping Stage-2 pruning depth $L_2$.
On Qwen3-VL-8B, divergence stays near 0.0168 through layer 14 before dropping twofold to 0.0087 at layer 16 and saturating thereafter, while LLaVA-Video-7B exhibits the same convergence knee at layer 16, matching the inverted-U accuracy peaks in Figure~\ref{fig:app-sensitivity}d.
At Stage~2 on Qwen3-VL-8B, Figure~\ref{fig:mechanisms}b shows that compatibility threshold $\tau$ partitions discarded tokens into 35.4\% hard-pruned incompatible distractors below $\tau$ and 64.6\% grafted compatible siblings above $\tau$.

Table~\ref{tab:app-mech} probes final-layer hidden-state Euclidean drift relative to unpruned decoding, correct-answer decision margin, downstream attention entropy, and output KL divergence across 192 stratified videos per backbone under identical visual token budgets.
Hard Pruning lowers attention entropy on Qwen3-VL-8B from 0.4507 to 0.4406 by removing background clutter, yet discards redundant sibling patches and leaves final-layer hidden drift at 2.629.
Blind Grafting preserves feature mass by folding every cut token into its nearest host, yet blurs attention entropy back toward unpruned levels at 0.4460 and raises hidden drift to 2.647 on Qwen3-VL-8B and 4.22 on LLaVA-Video-7B.

As an additional smoothing control, Random-Neighbor Control grafts cut tokens onto random retained hosts using matched weight magnitudes, incurring the largest hidden-state drift on both backbones at 2.685 and 4.30 together with the highest output KL divergence on LLaVA-Video-7B at 0.0171.
In contrast, ResGraft maintains sharp attention entropy at 0.4405, achieves the lowest hidden-state drift on both backbones, elevates answer margin above unpruned decoding on Qwen3-VL-8B at 2.274, and reaches the highest accuracy on LLaVA-Video-7B at 61.46\%.

\section{First-Order Taylor Attribution}
\label{app:mech-taylor}

Table~\ref{tab:app-taylor} reports Spearman rank correlation $\rho$ and Top-25\% causal recall against exact first-order Taylor answer-margin gradients computed via backpropagation through the frozen decoder at both Stage-1 and Stage-2 boundaries.
Visual feature norm correlates negatively with true decision sensitivity at every depth across both backbones, yielding Top-25\% causal recall below the 25\% random baseline between 20.48\% and 23.79\%.

At early consolidation depths $L_1$, cross-modal query grounding has not yet emerged, confirming why early compression should discard local spatial redundancy conservatively rather than attempt aggressive question-specific pruning.
Once semantic convergence completes at layer 16, output-projection Gram attribution surges across both backbones, with zero-shot Gram Dual reaching a Spearman correlation of 0.418 and 46.42\% recall on Qwen3-VL-8B, and calibrated ResGraft reaching 0.510 and 52.31\% recall on LLaVA-Video-7B, exceeding Visual Norm by 31.83 percentage points.

\section{OOD and Corruption Robustness}
\label{app:mech-stress}

\begin{table*}[t]
  \centering
  \caption{\textbf{Out-of-distribution distractor-injection and visual corruption robustness across Qwen3-VL-8B and LLaVA-Video-7B.}
    Synthetic OOD injection replaces 25\% or 50\% of frames with unrelated videos across 128 Qwen3-VL-8B and 96 LLaVA-Video-7B samples, while corruption tests apply additive Gaussian noise of standard deviation 25 or 25\% random frame blackout.
    Dashes indicate metrics inapplicable to unpruned or non-grafting baselines, and bold marks the best compressed score per row.}
  \label{tab:app-needle}
  \begingroup
  \fontsize{7.5}{8.8}\selectfont
  \setlength{\tabcolsep}{3.0pt}
  \renewcommand{\arraystretch}{0.95}
  \begin{tabularx}{\textwidth}{@{}ll*{5}{>{\centering\arraybackslash}X}@{}}
    \toprule
    \textbf{Condition} & \textbf{Metric} & \textbf{Full} & \textbf{Entry Norm} & \textbf{Hard Pruning} & \textbf{Blind Grafting} & \textbf{ResGraft} \\
    \midrule
    \multicolumn{7}{@{}l@{}}{\textbf{Qwen3-VL-8B}} \\
    25\% OOD Injection & OOD Leakage \%$\downarrow$ & --- & --- & --- & 2.12 & \textbf{0.20} \\
    50\% OOD Injection & Signal Recall \%$\uparrow$ & --- & 51.94 & \textbf{63.68} & 63.65 & \textbf{63.68} \\
    50\% OOD Injection & Distractor Rejection \%$\uparrow$ & --- & 46.16 & \textbf{57.89} & 57.87 & \textbf{57.89} \\
    50\% OOD Injection & OOD Leakage \%$\downarrow$ & --- & --- & --- & 6.13 & \textbf{0.86} \\
    50\% OOD Injection & Downstream Accuracy \%$\uparrow$ & 55.47 & \textbf{55.47} & 54.69 & 54.69 & \textbf{55.47} \\
    Gaussian Noise & Accuracy \%$\uparrow$ & 53.12 & 50.00 & \textbf{53.12} & \textbf{53.12} & \textbf{53.12} \\
    Frame Blackout & Accuracy \%$\uparrow$ & 58.59 & \textbf{59.38} & 58.59 & 58.59 & 58.59 \\
    \midrule
    \multicolumn{7}{@{}l@{}}{\textbf{LLaVA-Video-7B}} \\
    25\% OOD Injection & OOD Leakage \%$\downarrow$ & --- & --- & --- & 4.70 & \textbf{1.62} \\
    50\% OOD Injection & Signal Recall \%$\uparrow$ & --- & 16.97 & \textbf{22.20} & \textbf{22.20} & \textbf{22.20} \\
    50\% OOD Injection & Distractor Rejection \%$\uparrow$ & --- & 84.32 & 89.54 & \textbf{89.55} & \textbf{89.55} \\
    50\% OOD Injection & OOD Leakage \%$\downarrow$ & --- & --- & --- & 11.01 & \textbf{2.56} \\
    50\% OOD Injection & Downstream Accuracy \%$\uparrow$ & 60.42 & 54.17 & 57.29 & 57.29 & \textbf{58.33} \\
    Gaussian Noise & Accuracy \%$\uparrow$ & 57.29 & 55.21 & \textbf{56.25} & \textbf{56.25} & 55.21 \\
    Frame Blackout & Accuracy \%$\uparrow$ & 59.38 & \textbf{60.42} & 59.38 & 57.29 & 57.29 \\
    \bottomrule
  \end{tabularx}
  \endgroup
\end{table*}

\begin{figure*}[t]
  \centering
  \includegraphics[width=\textwidth]{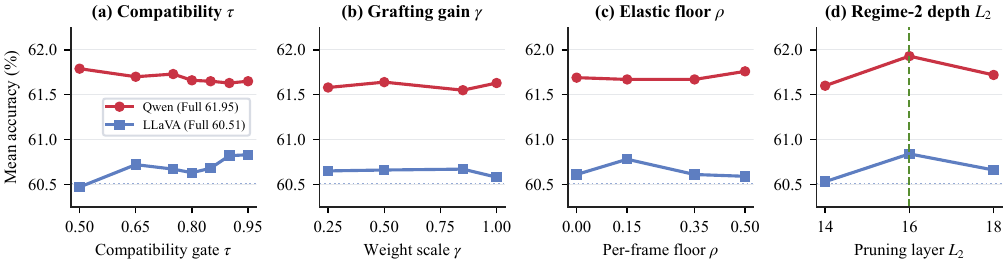}
  \caption{\textbf{Wide hyperparameter sensitivity plateaus across Qwen3-VL-8B and LLaVA-Video-7B.}
    In Panels~a through~c, mean accuracy across all 6,208 questions remains flat across broad intervals of compatibility threshold $\tau$, grafting gain $\gamma$, and floor ratio $\rho$, dipping below unpruned LLaVA-Video-7B accuracy only when loose $\tau$ admits distractors.
    In Panel~d, official depth sweeps confirm a clear inverted-U peak at layer 16 on both backbones.}
  \label{fig:app-sensitivity}
\end{figure*}

Figure~\ref{fig:mechanisms}c and Table~\ref{tab:app-needle} evaluate robustness under two controlled protocols: synthetic OOD distractor injection replacing 8 or 16 frames of each 32-frame video with unrelated videos across 128 Qwen3-VL-8B and 96 LLaVA-Video-7B samples, and pixel corruption applying additive Gaussian noise of standard deviation 25 or 25\% random frame blackout.
Under synthetic OOD injection, Blind Grafting leaks 2.12\% to 11.01\% of grafting weight from unrelated OOD frames directly into true-video host tokens.
By gating grafting at threshold $\tau$, ResGraft cuts OOD leakage by 10.6 times at 25\% OOD and 7.1 times at 50\% OOD on Qwen3-VL-8B, and by 2.9 to 4.3 times on LLaVA-Video-7B, while surpassing Entry Norm in distractor rejection by 11.74 percentage points on Qwen3-VL-8B and 5.23 points on LLaVA-Video-7B.
At 50\% OOD contamination, ResGraft matches unpruned Qwen3-VL-8B accuracy at 55.47\% and outperforms Entry Norm by 4.16 points and both Hard Pruning and Blind Grafting by 1.04 points on LLaVA-Video-7B.
Under Gaussian noise, ResGraft preserves 100.0\% of unpruned accuracy on Qwen3-VL-8B while exceeding Entry Norm by 3.12 points, and retains over 96.4\% of unpruned accuracy across both corruption protocols on LLaVA-Video-7B.

\section{Multi-Budget Pareto Sweeps, Sensitivity, and Frame Scaling}
\label{app:pareto}

\subsection{Multi-Budget Pareto Comparison}
\label{app:pareto-table}

Table~\ref{tab:app-pareto} provides the complete FlashAttention-2 SDPA Pareto sweeps plotted in Figure~\ref{fig:pareto} across all 6,208 questions per backbone, covering ResGraft, Two-Regime FastV, and late-depth GlimpsePrune across all evaluated budgets.
On Qwen3-VL-8B, sweeping Stage-2 budget $B_2$ from 256 to 1,280 moves ResGraft smoothly from 60.58\% at 858 average tokens to 61.75\% at 1,427 tokens, outperforming Two-Regime FastV at every matched budget and matching GlimpsePrune's late-depth accuracy band at substantially lower token-layer compute.
On LLaVA-Video-7B, jointly scaling Stage-1 and Stage-2 budgets with Stage-2 capped at 1,024 spans 1,390 to 3,529 average visual tokens per layer, surpassing Two-Regime FastV across all seven operating points by up to 1.77 percentage points and reaching 60.57\% at 2,651 tokens and 60.65\% at 3,529 tokens while cutting average token-layers by 42.2\% relative to GlimpsePrune at 4,585 tokens.
Because GlimpsePrune retains all visual tokens through layer 24 on Qwen3-VL-8B and layer 19 on LLaVA-Video-7B, even sweeping its final budget from 256 to 1,024 tokens remains structurally bounded within 1,376 to 1,632 average tokens on Qwen3-VL-8B and 4,338 to 4,585 on LLaVA-Video-7B.

Controlled zero-shot schedule comparisons on LLaVA-Video-7B further confirm that two-regime scheduling outperforms single-depth pruning at lower compute: placing boundaries at layers 4 and 14 reaches 60.53\% at 2,505.1 average tokens compared to 58.20\% at 2,898.3 tokens for single-depth pruning at layer 10, while placing boundaries at layers 4 and 16 reaches 60.64\% at 2,651.4 tokens compared to 60.13\% at 3,648.0 tokens for single-depth pruning at layer 14.

\begin{table}[t]
  \centering
  \caption{\textbf{Multi-budget Pareto sweeps under uniform FlashAttention-2 SDPA across 6,208 questions per backbone.}
    Columns list Stage-1 budget $B_1$, Stage-2 budget $B_2$, and average visual tokens per layer, pairing ResGraft directly with matched-budget Two-Regime FastV.
    Single-stage GlimpsePrune has no Stage-1 budget $B_1$ and is evaluated independently of the two-regime FastV schedule, marked by dashes, with bold denoting matched-budget wins.}
  \label{tab:app-pareto}
  \begingroup
  \renewcommand{\arraystretch}{0.88}
  \setlength{\tabcolsep}{3.0pt}
  \resizebox{\columnwidth}{!}{%
  \begin{tabular}{@{}lrrrrr@{}}
    \toprule
    \textbf{Backbone and Method} & \multicolumn{2}{c}{\textbf{Budget}} & \textbf{Avg.\ Tok} & \textbf{FastV} & \textbf{Method} \\
    \cmidrule(lr){2-3}
    & $B_1$ & $B_2$ & & \% & \% \\
    \midrule
    Qwen3-VL-8B, ResGraft & 1,536 & 256 & 858.2 & 60.16 & \textbf{60.58} \\
    Qwen3-VL-8B, ResGraft & 1,536 & 512 & 1,000.4 & 60.79 & \textbf{61.57} \\
    Qwen3-VL-8B, ResGraft & 1,536 & 768 & 1,142.7 & 61.13 & \textbf{61.66} \\
    Qwen3-VL-8B, ResGraft & 1,536 & 1,024 & 1,284.9 & 61.28 & \textbf{61.59} \\
    Qwen3-VL-8B, ResGraft & 1,536 & 1,280 & 1,427.1 & 61.42 & \textbf{61.75} \\
    Qwen3-VL-8B, GlimpsePrune & --- & 256 & 1,376.0 & --- & 61.74 \\
    Qwen3-VL-8B, GlimpsePrune & --- & 512 & 1,461.3 & --- & 61.79 \\
    Qwen3-VL-8B, GlimpsePrune & --- & 768 & 1,546.7 & --- & 61.77 \\
    Qwen3-VL-8B, GlimpsePrune & --- & 1,024 & 1,632.0 & --- & 61.81 \\
    \midrule
    LLaVA-Video-7B, ResGraft & 768 & 384 & 1,389.7 & 56.19 & \textbf{57.93} \\
    LLaVA-Video-7B, ResGraft & 1,024 & 512 & 1,554.3 & 56.99 & \textbf{58.76} \\
    LLaVA-Video-7B, ResGraft & 1,536 & 768 & 1,883.4 & 58.42 & \textbf{59.39} \\
    LLaVA-Video-7B, ResGraft & 2,304 & 768 & 2,212.6 & 58.99 & \textbf{60.27} \\
    LLaVA-Video-7B, ResGraft & 3,072 & 1,024 & 2,651.4 & 59.71 & \textbf{60.57} \\
    LLaVA-Video-7B, ResGraft & 4,096 & 1,024 & 3,090.3 & 60.18 & \textbf{60.31} \\
    LLaVA-Video-7B, ResGraft & 5,120 & 1,024 & 3,529.1 & 60.63 & \textbf{60.65} \\
    LLaVA-Video-7B, GlimpsePrune & --- & 256 & 4,338.3 & --- & 60.69 \\
    LLaVA-Video-7B, GlimpsePrune & --- & 512 & 4,420.6 & --- & 60.68 \\
    LLaVA-Video-7B, GlimpsePrune & --- & 768 & 4,502.9 & --- & 60.71 \\
    LLaVA-Video-7B, GlimpsePrune & --- & 1,024 & 4,585.1 & --- & 60.57 \\
    \bottomrule
  \end{tabular}}
  \endgroup
\end{table}

\subsection{Sensitivity and 128-Frame Scaling}
\label{app:sens-scaling}

\begin{figure*}[t]
  \centering
  \includegraphics[width=\textwidth]{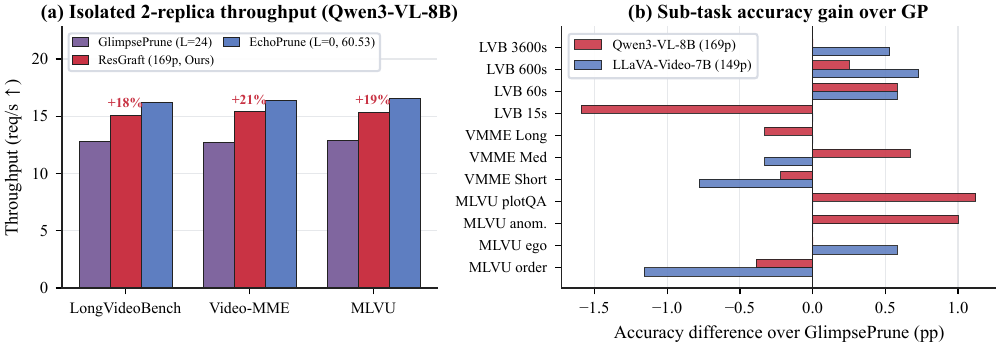}
  \caption{\textbf{Isolated two-replica serving throughput and sub-task accuracy profile.}
    In Panel~a, isolated two-replica Qwen3-VL-8B throughput under uniform FlashAttention-2 SDPA shows that ResGraft delivers 18.2\% to 20.6\% speedups over GlimpsePrune while leading both Table~\ref{tab:main-results} and Table~\ref{tab:fine-grained}.
    In Panel~b, per-category and seven-task MLVU accuracy differences relative to GlimpsePrune show consistent gains across long-horizon and narrative tasks.}
  \label{fig:app-efficiency-boundary}
\end{figure*}

Figure~\ref{fig:app-sensitivity} evaluates sensitivity across all four schedule and grafting hyperparameters over 6,208 questions per backbone.
Across compatibility threshold $\tau$ spanning 0.65 to 0.95, Qwen3-VL-8B varies by only 0.10 percentage points between 61.63\% and 61.73\%, while every LLaVA-Video-7B setting stays above unpruned Full between 60.63\% and 60.83\%, dropping below Full only when loose $\tau$ equal to 0.50 allows incompatible distractors to enter host states.
Similarly, accuracy varies by at most 0.11 points across grafting gain $\gamma$ from 0.25 to 1.00 and remains stable across floor ratio $\rho$ from 0.00 to 0.50.
Depth sweeps in Panel~d confirm a consistent inverted-U peak at layer 16 on both backbones, reaching 61.93\% on Qwen3-VL-8B compared to 61.60\% at layer 14 and 61.72\% at layer 18, and 60.84\% on LLaVA-Video-7B compared to 60.53\% and 60.66\%.

Beyond fixed 32-frame inputs, scaling Qwen3-VL-8B temporal sampling fourfold from 32 to 128 frames expands input visual tokens to 7,744 while keeping the final visual budget fixed at 1,024 tokens, corresponding to an 86.8\% compression ratio.
Under this constant deep-layer budget, ResGraft elevates mean MCQA accuracy from 61.63\% to 62.89\%, exceeding 32-frame unpruned decoding by 0.94 percentage points while holding deep-layer attention cost and KV-cache memory invariant as sampling density increases fourfold.

\section{Throughput Profile and Sub-Task Breakdown}
\label{app:errors}

\subsection{Isolated Two-Replica Throughput Profile}
\label{app:throughput-profile}

Figure~\ref{fig:app-efficiency-boundary}a visualizes the isolated two-replica throughput gains reported in Table~\ref{tab:app-qwen-eff} across LongVideoBench, Video-MME, and MLVU.
Because ResGraft removes auxiliary visual descriptor networks and finishes semantic compaction before layer 16 instead of layer 24, throughput gains remain uniform across all three benchmarks at 18.2\% on LongVideoBench, 20.6\% on Video-MME, and 19.2\% on MLVU.
Panel~b pairs these serving gains with per-subset accuracy differences over GlimpsePrune across both calibrated backbones, illustrating how accuracy improvements concentrate on multi-minute and narrative reasoning tasks.

\subsection{Duration and Seven-Task MLVU Breakdown}
\label{app:subtask-table}

Table~\ref{tab:app-mlvu7} details accuracy across every LongVideoBench duration group, Video-MME duration split, and all seven MLVU multiple-choice tasks for both Qwen3-VL-8B and LLaVA-Video-7B relative to GlimpsePrune.
ResGraft achieves its widest gains on multi-minute reasoning and narrative comprehension, including LongVideoBench 60s, 600s, and 3600s subsets as well as MLVU PlotQA, Anomaly, and Ego, where mid-decoder residual-write attribution removes cross-minute visual clutter while preserving key narrative events.

\begin{table}[!htbp]
  \centering
  \caption{\textbf{Fine-grained duration and seven-task MLVU accuracy breakdown comparing ResGraft and GlimpsePrune.}
    Results cover all four LongVideoBench duration groups, three Video-MME splits, and seven MLVU tasks using the locked checkpoint per backbone from Table~\ref{tab:main-results}.
    Column $N$ gives counts, $\Delta$ gives point gains over GlimpsePrune, and bold marks the higher score.}
  \label{tab:app-mlvu7}
  \begingroup
  \setlength{\tabcolsep}{2.6pt}
  \renewcommand{\arraystretch}{0.92}
  \resizebox{\columnwidth}{!}{%
  \begin{tabular}{@{}lrrrrrrr@{}}
    \toprule
    \textbf{Subset or Task} & \textbf{$N$}
      & \multicolumn{3}{c}{\textbf{Qwen3-VL-8B}}
      & \multicolumn{3}{c}{\textbf{LLaVA-Video-7B}} \\
    \cmidrule(lr){3-5}\cmidrule(lr){6-8}
    & & Ours & GP & $\Delta$ & Ours & GP & $\Delta$ \\
    \midrule
    LVB 3600s & 564 & 49.11 & 49.11 & $0.00$ & \textbf{46.99} & 46.45 & $+0.53$ \\
    LVB 600s & 412 & \textbf{58.50} & 58.25 & $+0.25$ & \textbf{56.55} & 55.83 & $+0.73$ \\
    LVB 60s & 172 & \textbf{70.35} & 69.77 & $+0.58$ & \textbf{70.93} & 70.35 & $+0.58$ \\
    LVB 15s & 189 & 75.66 & \textbf{77.25} & $-1.59$ & 70.37 & 70.37 & $0.00$ \\
    VMME Long & 900 & 54.56 & \textbf{54.89} & $-0.33$ & 50.67 & 50.67 & $0.00$ \\
    VMME Medium & 900 & \textbf{60.89} & 60.22 & $+0.67$ & 57.56 & \textbf{57.89} & $-0.33$ \\
    VMME Short & 900 & 74.11 & \textbf{74.33} & $-0.22$ & 73.89 & \textbf{74.67} & $-0.78$ \\
    \midrule
    MLVU PlotQA & 538 & \textbf{68.96} & 67.84 & $+1.12$ & 69.89 & 69.89 & $0.00$ \\
    MLVU Anomaly & 200 & \textbf{76.00} & 75.00 & $+1.00$ & 54.00 & 54.00 & $0.00$ \\
    MLVU Ego & 350 & 57.43 & 57.43 & $0.00$ & \textbf{66.29} & 65.71 & $+0.57$ \\
    MLVU Count & 206 & \textbf{28.16} & 27.67 & $+0.49$ & 30.58 & \textbf{31.07} & $-0.49$ \\
    MLVU Needle & 355 & 67.89 & \textbf{68.45} & $-0.56$ & \textbf{81.69} & 81.41 & $+0.28$ \\
    MLVU Topic & 263 & 88.59 & \textbf{89.35} & $-0.76$ & \textbf{80.99} & 80.61 & $+0.38$ \\
    MLVU Order & 259 & 52.51 & \textbf{52.90} & $-0.39$ & 54.05 & \textbf{55.21} & $-1.16$ \\
    \bottomrule
  \end{tabular}}
  \endgroup
\end{table}

On ultra-short, high-spatial-density clips such as LongVideoBench 15s and Video-MME Short, where small text and fine object counts concentrate into fewer frames, and on chronological ordering in MLVU Order, deeper early retention preserves slightly higher local density, making query-adaptive Stage-1 budgets a direct extension for short-clip specialization.